\documentclass[10pt,twocolumn,letterpaper]{article}
\usepackage[pagenumbers]{cvpr}
\usepackage[utf8]{inputenc}
\usepackage[T1]{fontenc}

\usepackage{booktabs}
\usepackage{makecell}

\usepackage{cuted}
\usepackage{caption}
\usepackage{colortbl}
\definecolor{oursbg}{RGB}{226,238,252}
\usepackage{algorithm}
\usepackage[noend]{algpseudocode}

\definecolor{cvprblue}{rgb}{0.21,0.49,0.74}
\usepackage[pagebackref,breaklinks,colorlinks,allcolors=cvprblue]{hyperref}

\def\confName{CVPR}
\def\confYear{2027}

\title{\textbf{STAR: Seeing Through Any Rig for Camera-to-LiDAR Rectification }}

\author{Zishen Wang$^{1,2,3}$ \qquad Runyi Huang$^{1,2,4}$ \qquad Lei He$^{1,2,*}$\\[0.3em]
\small $^{1}$The School of Vehicle and Mobility, Tsinghua University\\
\small $^{2}$The State Key Laboratory of Intelligent Green Vehicle and Mobility, Tsinghua University\\
\small $^{3}$Beihang University \qquad $^{4}$College of AI, Tsinghua University
}

\newcommand\StarPara[1]{\par\addvspace{3pt plus 1pt}\noindent\textbf{#1}}

\begin{document}
\maketitle
\begin{strip}
    \centering
    \includegraphics[width=\textwidth]{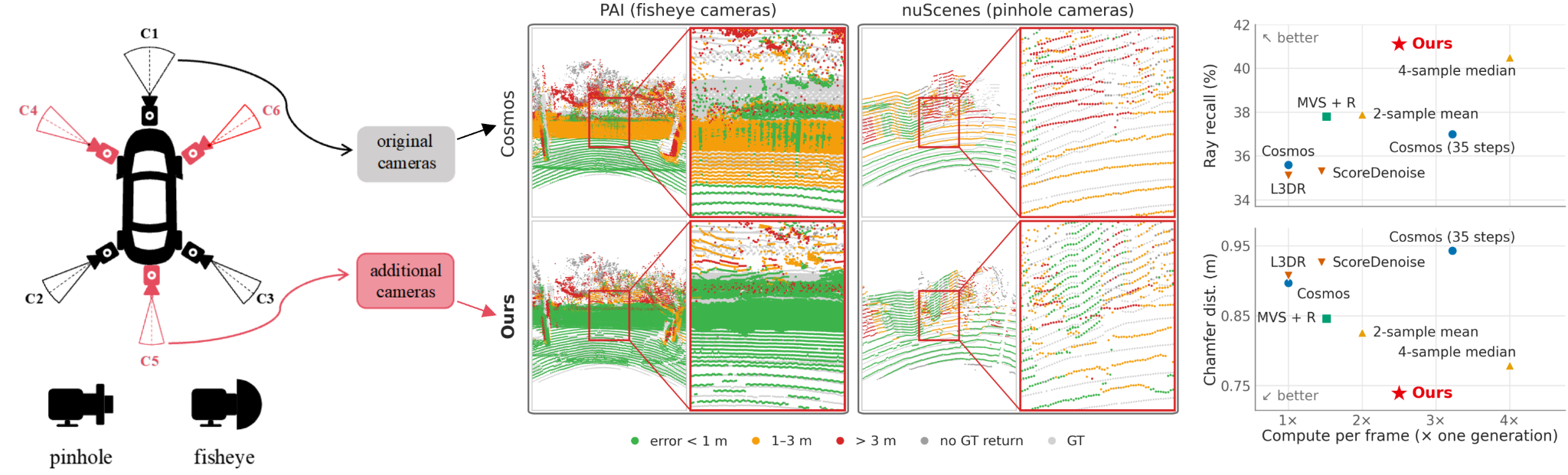}
    \captionof{figure}{\textbf{Range Correction with Additional Camera Observations.} Left: conditioning and auxiliary cameras. Middle: Cosmos (top) and STAR (bottom) on PAI (fisheye) and nuScenes (pinhole) datasets, colored by per-ray range error; red boxes indicate enlarged regions. Right: quality--cost comparison on PAI. STAR reduces Chamfer distance by 17.6\% relative to single-sample generation at $2.5\times$ its cost.}
    \label{fig:teaser}
\end{strip}
{\renewcommand{\thefootnote}{}\footnotetext{$^{*}$Corresponding author: \href{mailto:helei2023@tsinghua.edu.cn}{\texttt{helei2023@tsinghua.edu.cn}}}}

\begin{abstract}
Camera-to-LiDAR generation enables scalable data synthesis for autonomous driving, but generated surfaces may appear geometrically plausible while lying at incorrect ranges. Existing post-generation rectification methods typically rely on local point-cloud geometry alone, without exploiting additional camera observations to resolve such range ambiguities. To address this issue, we propose STAR, \textbf{S}eeing \textbf{T}hrough \textbf{A}ny \textbf{R}ig for Camera-to-LiDAR Rectification, an observation-guided framework that rectifies generated scans without updating the underlying generator. We introduce a Multi-Source Range Proposer to construct complementary range hypotheses along each LiDAR return ray. To assess these hypotheses, we develop a Camera-Adaptive Evidence Verifier that uses temporal image evidence and candidate context to predict independent reliability scores. Based on these scores, a Risk-Aware Range Selector is designed to incorporate local geometric risk into discrete per-ray range selection. Leveraging calibrated camera projections, STAR integrates observations from an arbitrary number of cameras, utilizing additional views and nearby frames beyond the generator's original conditioning inputs. The original return mask and ray directions are preserved throughout rectification. Experiments on the PAI-Confirm test subset of the PhysicalAI-Autonomous-Vehicles (PAI) dataset show a 17.6\% reduction in Chamfer distance (CD) compared to single-sample generation. When adapted and evaluated on nuScenes, STAR also reduces CD by 10.4\% on held-out scenes. Both evaluations also show improvements in F1-score and ray recall, together with lower Root Mean Squared Error (RMSE).
\end{abstract}

\section{Introduction}
\label{sec:intro}
Camera-to-LiDAR generation offers a scalable way to construct autonomous driving data from widely available camera imagery. Existing generators learn image-conditioned point-cloud distributions and recover plausible layouts of roads, vehicles, and buildings. However, plausible scene structure does not guarantee accurate surface ranges (Fig.~\ref{fig:teaser}). Generated objects may retain their shapes while being spatially displaced, and depth boundaries may contain floating points. Meanwhile, cameras with different viewpoints and imaging models capture complementary observations of the same scene, providing additional evidence for rectifying generated LiDAR.

Despite this opportunity, identifying reliable range corrections remains challenging, as local geometric plausibility does not establish agreement with the observed scene. Post-generation methods such as L3DR~\cite{liu2026l3dr} use residual refinement to repair artifacts, including depth bleeding and wavy surfaces. Although effective for local geometric repair, point-cloud structure alone may not resolve the ambiguity of a plausible but displaced surface. Aggregating multiple generated samples provides another strategy, but combining ranges associated with different surfaces can create positions unsupported by any observation and alter originally correct returns. These limitations motivate explicitly determining which range hypothesis is supported by the available camera observations.

To tackle this problem, we propose \textbf{STAR}, \textbf{S}eeing \textbf{T}hrough \textbf{A}ny \textbf{R}ig for Camera-to-LiDAR Rectification, an observation-guided framework for frozen generators. Inspired by multi-view geometric verification, we treat predicted ranges as hypotheses to be checked against image observations. A Multi-Source Range Proposer constructs complementary candidates from generation samples, residual refinement, image depth, and temporal search. A Camera-Adaptive Evidence Verifier assesses their visual support, and a Risk-Aware Range Selector combines candidate scores with geometric information to select one range per ray. STAR preserves the original return mask and ray directions while keeping the generator unchanged.

Furthermore, useful verification evidence extends beyond the camera configuration used during generation. Additional cameras and nearby frames provide complementary viewpoints, but their counts, fields of view, and projection models may vary. Restricting rectification to a fixed set of conditioning views leaves these observations unused. The Camera-Adaptive Evidence Verifier uses camera calibration and ego-motion to establish correspondences between range candidates and the available images. This formulation supports arbitrary numbers and types of calibrated cameras at the rectification stage. Each candidate is evaluated independently, accommodating cases where several candidates are valid or none is valid. This design enables compact trainable modules to exploit additional observations without retraining or fine-tuning the generator.

Our main contributions are as follows.
\begin{itemize}
    \item We introduce STAR, an observation-guided rectification framework for Camera-to-LiDAR generators. STAR supports arbitrary numbers and types of calibrated cameras for post-generation verification without retraining or fine-tuning the generator.
    \item We develop a lightweight propose--verify--select framework that combines complementary range hypotheses, independent verification using image evidence, and geometry-informed risk-aware selection.
    \item Comparative experiments, ablation studies, and cross-dataset adaptation validate the effectiveness of STAR. Relative to single-sample generation, STAR reduces Chamfer distance by approximately 17.6\% on the PhysicalAI-Autonomous-Vehicles~\cite{nvidia2025paiav} test subset and 10.4\% on held-out nuScenes~\cite{caesar2020nuscenes} scenes after adaptation training, while improving F1 and ray recall and reducing Root Mean Squared Error (RMSE).
\end{itemize}

\section{Related Work}
\label{sec:related}
\begin{figure*}[t]
    \centering
    \includegraphics[width=1\linewidth]{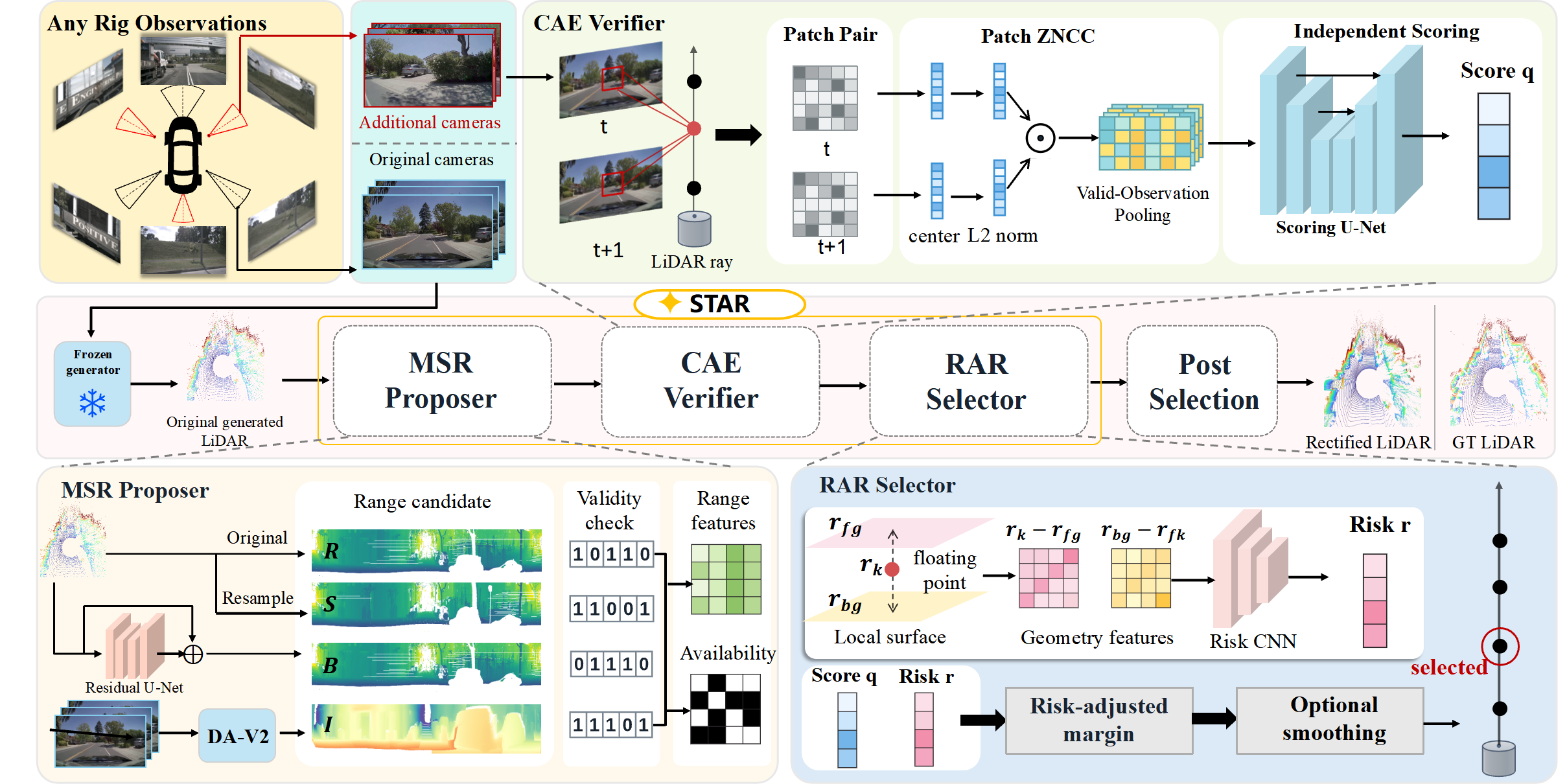}
   \caption{\textbf{Overview of STAR.} Given an initial LiDAR scan from a frozen generator, \textbf{the MSR Proposer} constructs four range candidates per ray from the original generation, resampling, residual refinement, and image-derived depth. \textbf{The CAE Verifier} pools temporal patch ZNCC over valid observations from the original and any additional cameras to assign each candidate a verification score (\textit{q}). \textbf{The RAR Selector} estimates geometric risk (\textit{r}) for each candidate and uses it to adjust the score margin when selecting one range per ray with optional smoothing. Post-selection applies gated far-range replacement and bounded plane adjustment. The pipeline preserves the return mask and ray directions.}

    \label{fig:overview}
\end{figure*}
\subsection{LiDAR Generation and Cross-Modal Modeling}

LiDAR generation learns scene distributions and sensor sampling patterns to synthesize realistic scans~\cite{zyrianov2025lidardm,wu2024text2lidar}. Early methods operate directly on the range view: LiDARGen~\cite{zyrianov2022lidargen} adopts score-based generation, and R2DM~\cite{nakashima2024r2dm} uses denoising diffusion~\cite{ho2020ddpm}. Instead of generating raw range images, UltraLiDAR~\cite{xiong2023ultralidar} learns a compact discrete representation, and RangeLDM~\cite{hu2024rangeldm} performs diffusion in a latent space~\cite{rombach2022ldm}. Beyond unconditional synthesis, camera-conditioned methods incorporate visual observations. LiDM~\cite{ran2024lidm} explores image-conditioned LiDAR generation, and Cosmos-Transfer-LidarGen~\cite{ren2025cosmosdrivedreams} maps multi-view images to LiDAR range images. To strengthen cross-modal alignment, X-Drive~\cite{xie2025xdrive} establishes local correspondences through epipolar geometry, and LiFi~\cite{zhou2026lifi} introduces range-aligned, uncertainty-aware geometric guidance together with cross-view semantic modeling. HoloDrive~\cite{wu2024holodrive} and Genesis~\cite{guo2025genesis} further extend this direction to joint image--LiDAR generation with temporal consistency. These methods improve the generator itself through better representations and cross-modal conditioning; STAR instead operates after generation, using additional camera observations to verify and rectify generated ranges while keeping the generator frozen.

\subsection{Point Cloud Denoising, Correction, and Depth Completion}

Point cloud denoising refines existing geometric estimates using only the input point cloud. PointCleanNet~\cite{rakotosaona2020pointcleannet} learns outlier removal and point displacement, while Score-Based Point Cloud Denoising (ScoreDenoise)~\cite{luo2021score} iteratively updates points using a learned score field. When images are available, depth completion methods such as Sparse-to-Dense~\cite{ma2018sparse}, NLSPN~\cite{park2020nlspn}, and CompletionFormer~\cite{zhang2023completionformer} combine RGB images with sparse depth measurements to predict dense depth, densifying real measurements rather than correcting erroneous ones. Closer to our setting, L3DR~\cite{liu2026l3dr} targets generated scans, using a 3D residual network and robust losses to repair range-view artifacts across diffusion models. However, like other denoising methods, it relies on the geometry of the input scan itself, which may not reveal that a plausible surface lies at an incorrect range. STAR shares this post-generation setting but verifies alternative range hypotheses against additional image evidence. It performs geometry-informed discrete selection under a fixed return mask and fixed ray directions, distinguishing its output constraints from point displacement and dense depth completion.

\subsection{Image-Based 3D Reconstruction}

Recovering scene geometry from images is a fundamental problem in computer vision. Monocular methods such as Depth Anything V2~\cite{yang2024dav2} and UniDepthV2~\cite{piccinelli2025unidepthv2} learn geometric priors for depth and metric 3D estimation from a single image. Multi-view approaches instead exploit correspondences across observations: MVSNet~\cite{yao2018mvsnet} constructs matching cost volumes through differentiable reprojection, while PatchmatchNet~\cite{wang2021patchmatchnet} learns to propagate and evaluate depth hypotheses. Removing the need for known camera parameters, DUSt3R~\cite{wang2024dust3r} reconstructs scenes through pointmap regression, and MASt3R~\cite{leroy2024mast3r} strengthens this formulation with dense local features for image matching. More recently, VGGT~\cite{wang2025vggt} unifies visual geometry prediction in a single model, and Depth Anything 3 (DA3)~\cite{lin2026da3} predicts spatially consistent geometry from varying numbers of input views, with or without known camera poses. Rather than reconstructing the scene directly from images, STAR uses image-based depth as one range candidate and multi-view photometric consistency as evidence for verifying generated ranges.

\section{Method}\label{sec:method}

STAR takes a generated scan from a frozen generator and outputs one corrected range per return ray, keeping the original return mask and ray directions fixed (Fig.~\ref{fig:overview}). A Multi-Source Range (MSR) Proposer constructs several range hypotheses per ray (Sec.~\ref{sec:proposer}). A Camera-Adaptive Evidence (CAE) Verifier evaluates each hypothesis using calibrated multi-frame camera observations (Sec.~\ref{sec:verifier}), and a Risk-Aware Range (RAR) Selector chooses one under a geometric risk penalty (Sec.~\ref{sec:selector}). Post-selection refinement is then applied (Sec.~\ref{sec:postsel}).

\subsection{MSR Proposer}\label{sec:proposer}

Generated surfaces can have plausible shapes but incorrect ranges. We construct alternative positions that camera observations can distinguish, combining variation from stochastic generation, structural corrections from range refinement, and geometry inferred from images.

For each original return ray $i\in\mathcal V_0$, let $\mathbf u_i$ be its unit direction and $\mathcal D_i$ the indexed collection of four core candidates:
\begin{equation}
\mathcal D_i =
\left(d_i^R,\ d_i^S,\
d_i^B,\ d_i^I\right).
\label{eq:range_candidates}
\end{equation}
Here, $\mathcal V_0$ is the original returning-ray set, $d_i^R$ is the original generated range, $d_i^S$ a second-sample range, $d_i^B$ a residual-refined range, and $d_i^I$ an image-derived range. We denote the $k$-th entry by $d_{i,k}$.

\StarPara{Generation samples.}
We retain $d_i^R$ and obtain $d_i^S$ by sampling the generator again with the same conditioning images and a different noise seed.

\StarPara{Residual refinement.}
A residual U-Net~\cite{ronneberger2015unet} takes the original range map $R$ and ray-direction map $\mathbf U$ as input and predicts per-ray residuals $\Delta d_i$. The refined candidate is
$d_i^B=\operatorname{clip}(d_i^R+\Delta d_i,r_{\min},r_{\max})$,
where $[r_{\min},r_{\max}]$ is the valid range interval. This candidate supplies a learned structural correction and serves as the default during selection.

\StarPara{Image depth.}
A pretrained Depth Anything V2-Small model~\cite{yang2024dav2} predicts relative depth. A per-camera RANSAC~\cite{fischler1981ransac} fit aligns it to metric scale in inverse range, using projected points from the generated scan as anchors. The aligned estimates are back-projected through the calibrated camera model, transformed into the LiDAR frame, and assigned to the LiDAR ray grid. Their distances from the LiDAR origin give $d_i^I$.

Availability is recorded by $a_{i,k}\in\{0,1\}$, with available indices $\mathcal K_i=\{k:a_{i,k}=1\}$.

\subsection{CAE Verifier}\label{sec:verifier}

Candidate construction provides alternatives but does not establish which position agrees with the scene. Camera translation produces range-dependent image reprojections, allowing temporal observations to distinguish positions along the same LiDAR ray.

\StarPara{Constructing image evidence.}
The photometric branch evaluates every core hypothesis. For hypothesis $k$, its point is $\mathbf p_{i,k}=d_{i,k}\mathbf u_i$. We locate its image observations through calibrated reprojection:
\begin{equation}
\mathbf x_{i,k}^{c,\tau}
=
\pi_c\left(
T_{c,\tau\leftarrow L,t}(\mathbf p_{i,k})
\right).
\label{eq:candidate_projection}
\end{equation}
Here, $t$ is the reference timestamp, $\tau$ is a camera-observation timestamp, and $L$ denotes the reference LiDAR frame. The transform $T_{c,\tau\leftarrow L,t}$ uses calibration and ego-motion to map points into camera $c$ at $\tau$. 
The camera-specific projection model $\pi_c$ maps the point to the image location $\mathbf x_{i,k}^{c,\tau}$. This formulation accommodates different camera models, including f-theta and pinhole projections.

For each camera, we compare the grayscale patch around the projected candidate location in the reference frame with the corresponding patches in later frames. For visible static surfaces, photometric agreement supports the hypothesized position. We summarize valid matches by their mean zero-mean normalized cross-correlation (ZNCC)~\cite{distefano2005zncc}:
\begin{equation}
v_{i,k}
=
\frac{1}{n_{i,k}}
\sum_{(c,\tau)\in\Omega_{i,k}}
z_{i,k}^{c,\tau},
\qquad n_{i,k}>0.
\label{eq:observation_support}
\end{equation}
Here, $\Omega_{i,k}$ contains valid camera--timestamp pairs, $z_{i,k}^{c,\tau}$ is their patch ZNCC, and $n_{i,k}=|\Omega_{i,k}|$ is the observation count. When no valid observation exists, both support and count are set to zero. Explicitly encoding the count distinguishes missing evidence from an observed zero correlation.
\StarPara{Scoring all candidates.}
A separate U-Net scorer combines these photometric features with all four candidate ranges, availability indicators, sampling disagreement, and local context. It predicts an independent sigmoid score $q_{i,k}\in(0,1)$ for each core candidate.
Several candidates may be correct simultaneously, and all may be incorrect. We therefore supervise each score as an independent binary prediction. The target $y_{i,k}$ equals one when a reference return exists and the absolute range error of the candidate is below 1~m, and zero otherwise. Each source contributes an equally weighted loss:
\begin{equation}
\mathcal L_{\mathrm{score}}
=
\sum_{k=1}^{4}
\frac{1}{|\mathcal A_k|}
\sum_{i\in\mathcal A_k}
\operatorname{BCE}(q_{i,k},y_{i,k}).
\label{eq:candidate_scoring_loss}
\end{equation}
Here, $\mathcal A_k$ contains training rays where candidate $k$ is available, $\operatorname{BCE}$ denotes binary cross-entropy, and empty terms are omitted.

\subsection{RAR Selector}\label{sec:selector}

Reliability scores estimate candidate correctness, while geometric risk identifies choices that could place returns between foreground and background surfaces. To solve this problem, we use a lightweight CNN to predict this floating-point risk, $\rho_{i,k}$, from local candidate geometry. 

We use the residual-refined candidate as the default and combine reliability, risk, and a default bias into selection margins. The available candidate with the largest resulting margin is selected:
\begin{align}
m_{i,k}
&=
q_{i,k}-q_{i,B}-w\rho_{i,k}
+\delta\,\mathbf 1[k=B],
\label{eq:risk_adjusted_margin}\\
k_i^\star
&\in
\arg\max_{k\in\mathcal K_i}\tilde m_{i,k}.
\label{eq:discrete_range_selection}
\end{align}
Here, $B$ indexes the residual-refined default, $w\ge0$ controls the risk penalty, and $\delta=0.05$ is the default bias. The indicator $\mathbf 1[k=B]$ equals one for the default and zero otherwise. Optional smoothing over range-consistent neighbors produces $\tilde m_{i,k}$.

The selected range is $d_i^{(1)}=d_{i,k_i^\star}$. Alternatives can win through higher reliability, lower geometric risk, or both. Discrete selection preserves an existing hypothesis, avoiding intermediate distances produced by averaging hypotheses on different surfaces. 

\begin{table*}[t]
\centering
\caption{Quantitative comparison on PAI-Confirm and PAI-500. F1 and recall are in \%; CD and RMSE are in m. Gen.: number of generated scans used for each output frame. The reported results are averaged over three training runs.  Best in bold, second best underlined.}
\label{tab:star_pai_main}
\begingroup
\small
\setlength{\tabcolsep}{4pt}
\renewcommand{\arraystretch}{1.0}
\begin{tabular}{lc*{4}{r}>{\hspace{8pt}}r*{3}{r}}
\toprule
& & \multicolumn{4}{c}{PAI-Confirm}
    & \multicolumn{4}{c}{PAI-500} \\
\cmidrule(lr){3-6}\cmidrule(l){7-10}
Method & Gen. & CD $\downarrow$ & F1 $\uparrow$ & Recall $\uparrow$ & RMSE $\downarrow$ & CD $\downarrow$ & F1 $\uparrow$ & Recall $\uparrow$ & RMSE $\downarrow$ \\
\midrule
\multicolumn{10}{l}{\textit{Generator only}} \\
\quad N10 & 1 & 0.897 & 75.60 & 35.58 & 9.74 & 0.992 & 73.23 & 34.56 & 10.31 \\
\quad N35  & 1 & 0.943 & 74.94 & 37.02 & 9.69 & 1.042 & 72.57 & 36.35 & 10.93 \\
\midrule
\multicolumn{10}{l}{\textit{Multi-sample aggregation}} \\
\quad Mean2 & 2 & 0.826 & 77.93 & 37.89 & 8.67 & 0.924 & 75.49 & 36.40 & 9.32 \\
\quad Kmed4  & 4 & \underline{0.779} & \underline{79.90} & \underline{40.48} & \underline{7.98} & \underline{0.882} & \underline{77.12} & \underline{38.82} & \underline{8.75} \\
\midrule
\multicolumn{10}{l}{\textit{Post-generation correction}} \\
\quad L3DR  & 1 & 0.907 & 75.29 & 35.08 & 9.71 & 0.998 & 72.99 & 34.38 & 10.27 \\
\quad L3DR + 2nd sample & 2 & 0.873 & 76.68 & 36.88 & 9.58 & 0.956 & 74.67 & 36.61 & 10.11 \\
\quad ScoreDenoise & 1 & 0.926 & 74.89 & 35.29 & 9.73 & 1.030 & 72.35 & 34.02 & 10.31 \\
\midrule
\multicolumn{10}{l}{\textit{Image-based reconstruction}} \\
\quad DA3+R & 1 & 0.900 & 75.35 & 35.41 & 9.93 & 1.012 & 72.56 & 33.48 & 10.79 \\
\quad MVS+R & 1 & 0.846 & 77.47 & 37.84 & 9.61 & 0.941 & 75.21 & 36.80 & 10.20 \\
\midrule
\multicolumn{10}{l}{\textit{Matched learned baseline}} \\
\quad Range regression & 2 & 0.816 & 78.72 & 37.32 & \textbf{7.76} & 0.912 & 76.74 & 36.83 & \textbf{8.46} \\

\specialrule{\lightrulewidth}{\aboverulesep}{0pt}
\rowcolor{oursbg}
\textbf{STAR (Ours)}\rule[-0.9ex]{0pt}{3.1ex} & 2 & \textbf{0.739} & \textbf{80.71} & \textbf{41.09} & 8.93 & \textbf{0.838} & \textbf{77.71} & \textbf{39.26} & 9.81 \\
\specialrule{\heavyrulewidth}{0pt}{\belowrulesep}
\end{tabular}
\endgroup
\end{table*}

\subsection{Post-Selection Refinement}\label{sec:postsel}

Two conservative steps follow selection. For eligible far-range rays, a coarse-to-fine ZNCC search along the original ray~\cite{collins1996spacesweep} proposes a new candidate $d_i^F$, which is retained only when the short- and long-baseline estimates agree. 
Replacing the selected range with $d_i^F$ is considered only when the first-stage selection remains unchanged after disabling both the risk penalty and smoothing. We use a lightweight MLP to score the first-stage selected range and the searched range, and the ray adopts $d_i^F$ only if
\begin{equation}
M_i=\tilde q_{i,F}-\tilde q_{i,\mathrm{ref}}-w\left(\rho_{i,F}-\rho_{i,k_i^\star}\right)>\delta,
\label{eq:far_replacement_margin}
\end{equation}
where $\tilde q$ denotes MLP correctness scores and $\rho_{i,F}$, $\rho_{i,k_i^\star}$ are the risks of the proposal and the first-stage choice; otherwise it keeps $d_i^{(1)}$. This gives $d_i^{(2)}$. 
Finally, we fit local planes to $d^{(2)}$ in a single pass and use reliable fits to move ranges along their corresponding rays by at most 0.1~m, producing $\hat d_i$. Larger moves and unreliable fits leave the ranges unchanged. 
Search, eligibility, and plane criteria are given in the supplementary material.

\section{Experiments}\label{sec:exp}
\begin{figure*}[!t]
    \centering
    \includegraphics[width=1\linewidth]{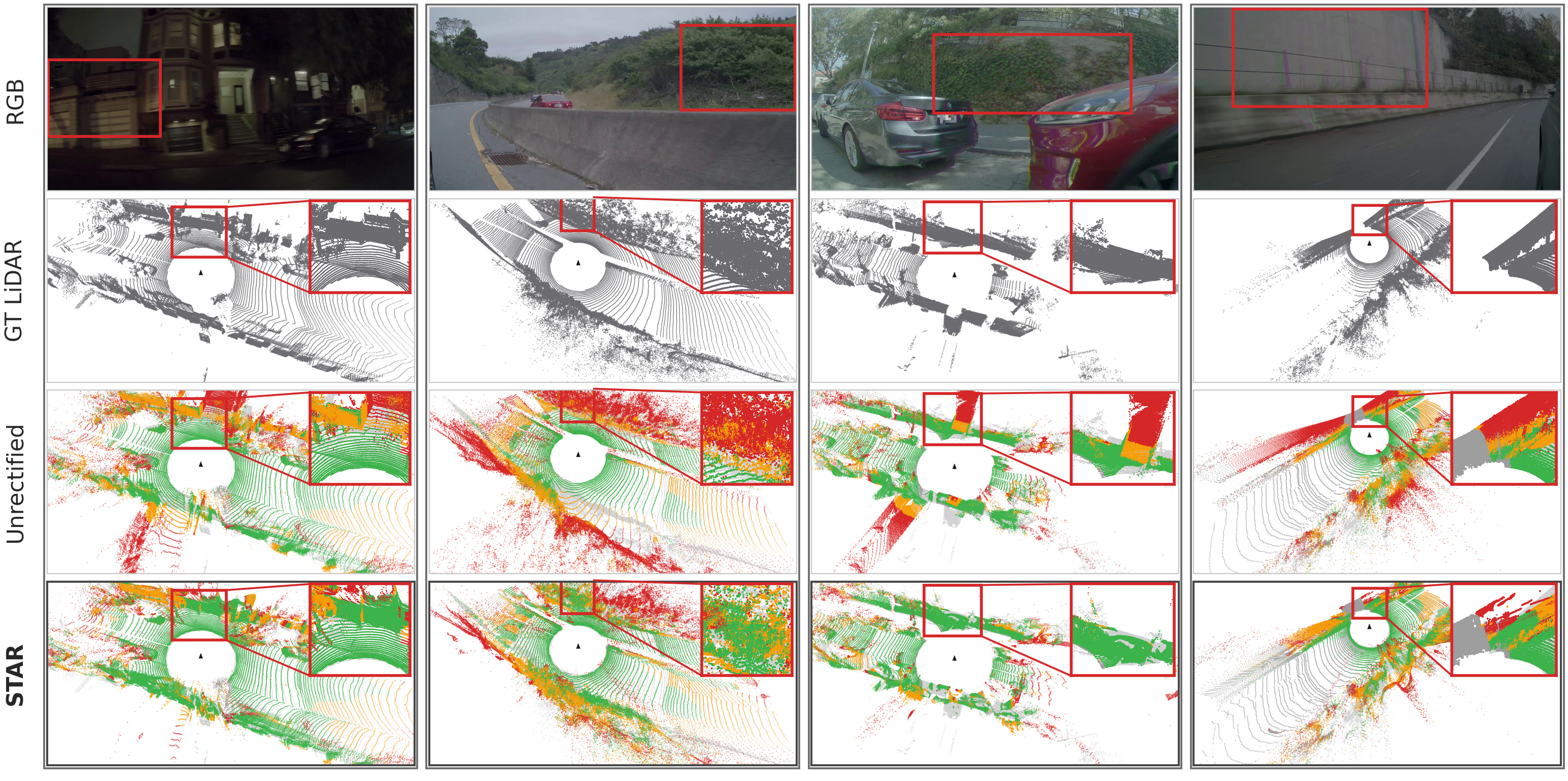}
    \caption{\textbf{Qualitative Range Rectification on PAI.} Rows: camera images, GT LiDAR, unrectified scans (10-step Cosmos), and STAR outputs. Red boxes indicate enlarged regions. In the last two rows, colors denote per-ray range error $e$, in meters: green ($e<1$), orange ($1\leq e<3$), and red ($e\geq 3$); light gray shows GT LiDAR, and dark gray marks predictions without reference returns.}
    \label{fig:qualitative}
\end{figure*}

\subsection{Experimental Settings}\label{sec:settings}

\StarPara{Dataset.} Main experiments use PhysicalAI-Autonomous-Vehicles (PAI)~\cite{nvidia2025paiav}. We train on 256 frames from 64 clips, select models on 10 development clips, and evaluate on PAI-Confirm (40 clips, 80 frames) and PAI-500 (500 clips, 500 frames). We use six f-theta fisheye cameras with 30$^\circ$--120$^\circ$ fields of view (FoVs): the three conditioning cameras used by the generator, together with additional cross-left, cross-right, and rear-tele cameras. Verification uses same-camera frames 0.1--0.3~s after the reference time, and far-range search uses frames within $\pm$1.5~s. For nuScenes~\cite{caesar2020nuscenes}, which uses pinhole cameras, STAR is trained on generated scans from 103 scenes, 16 of them for configuration selection, and evaluated once on keyframes 8 and 28 of 119 held-out scenes (238 frames).

\StarPara{Evaluation Metrics.} We report Chamfer distance (CD)~\cite{fan2017point}, F1~\cite{knapitsch2017tanks} with a 1~m threshold, radial range root mean squared error (RMSE) on rays with valid returns in both the reference and predicted scans, and ray recall, defined as the fraction of reference-return rays predicted within 1~m difference. All methods are evaluated on the full 360$^\circ$ ray grid with reference and predicted ranges within $[6.5, 90]$~m and a fixed return set.

\StarPara{Baselines.} All methods start from the same Cosmos-Drive-Dreams scans~\cite{ren2025cosmosdrivedreams} (10-step DDIM~\cite{song2021ddim}; the seed-0 sample is the unrectified scan $R$) and keep the return mask. We compare against (i) the generator with 10 or 35 sampling steps (N10, N35); (ii) multi-sample aggregation: a two-sample mean (Mean2) and a four-sample median (Kmed4); (iii) post-generation correction: L3DR~\cite{liu2026l3dr}, retrained on our PAI split with its official configuration, with and without the second sample, and ScoreDenoise~\cite{luo2021score} with official weights; (iv) image-based reconstruction: DA3~\cite{lin2026da3} and multi-view stereo (MVS)~\cite{schoenberger2016mvs}, which use STAR's camera observations and replace $R$ only where confident; and (v) range regression, which directly regresses ranges with STAR's inputs, backbone, training data, budget, and model selection. 

\subsection{Implementation Details}\label{sec:impl}
The range refiner and candidate scorer are three-level residual U-Nets~\cite{ronneberger2015unet} on the $128\times1792$ range grid; the risk network is a four-layer dilated CNN and the far-range head is an MLP, totaling 6.37~M trainable parameters. All four networks are trained from scratch for 3,000 steps with AdamW~\cite{loshchilov2019adamw} on a single 96~GB GPU.  Architectures, losses, hyperparameters, and the full selection protocol are in supplementary.
\subsection{Main Results}\label{sec:results}

STAR achieves the lowest CD and the highest F1 and ray recall on both PAI subsets (Table~\ref{tab:star_pai_main}). Relative to single-sample generation, CD drops by 17.6\% on PAI-Confirm and 15.5\% on PAI-500. The gain persists at a fixed sampling budget: even when L3DR receives a second sample, STAR has a paired ray recall advantage of 2.65 percentage points on PAI-500. On PAI-Confirm, STAR also achieves 12.6\% lower CD than MVS+R, which uses the same camera observations to reconstruct replacement ranges. The matched regression comparison shows where STAR gives up accuracy. On PAI-500, STAR brings 2.43 percentage points more reference rays within the 1~m error threshold, and direct regression has lower radial RMSE (8.46 vs.\ 9.81~m). One possible explanation is how the methods handle rays with plausible ranges on both foreground and background surfaces. An intermediate prediction can limit the error of committing to the wrong surface, at the cost of placing a return between the two. Selecting a candidate can recover the correct surface, and a wrong choice can incur a larger radial error.

\subsection{Qualitative Results}\label{sec:qual}

\begin{figure*}[!t]
\centering
\includegraphics[width=\linewidth]{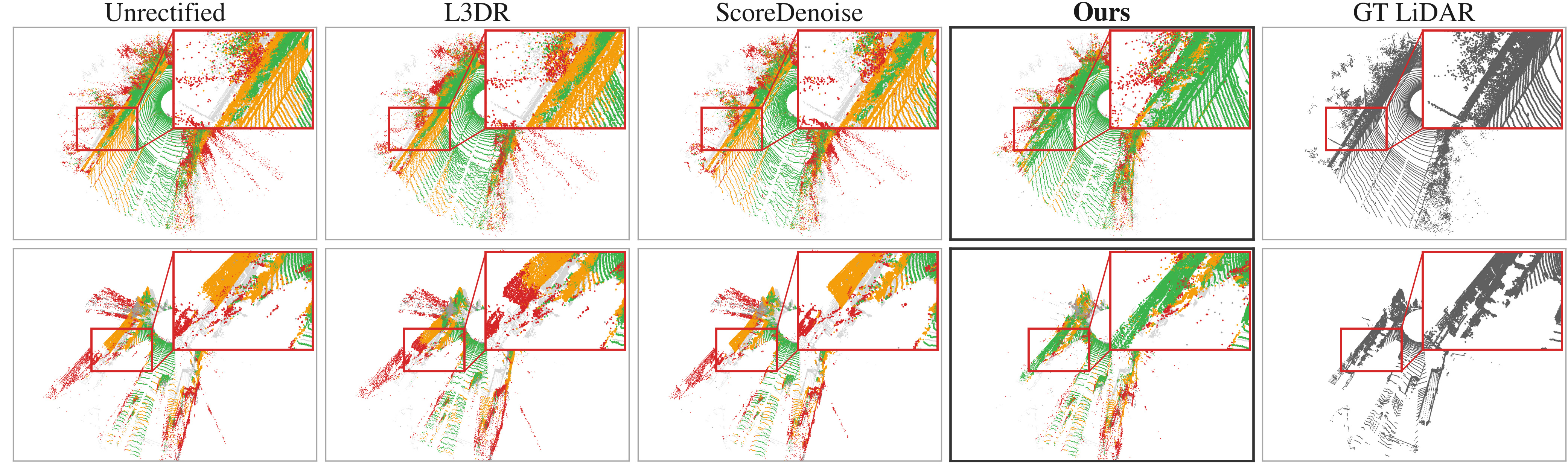}
\caption{\textbf{Full-Scene Comparison with L3DR and ScoreDenoise on PAI.} The two rows show two representative scenes. Red boxes indicate enlarged regions; colors follow Fig.~\ref{fig:qualitative}.}
\label{fig:fullscene}
\end{figure*}

Figure~\ref{fig:qualitative} compares unrectified scans with STAR across four scenes, alongside the corresponding camera observations. Although the generated scans recover the overall scene layout, the highlighted regions exhibit local surface distortions. STAR rectifies these structures while retaining the surrounding scene organization. In particular, the pronounced protruding structure in the third example is substantially reduced, while the building and wall regions show more coherent local geometry. The nighttime example further illustrates rectification under low illumination. Figure~\ref{fig:fullscene} shows complete PAI scenes, comparing STAR with L3DR and ScoreDenoise, and Fig.~\ref{fig:gen_nus} shows held-out nuScenes scenes.

\enlargethispage{\baselineskip}
\subsection{Ablation Studies}\label{sec:ablation}

We ablate STAR on PAI-Confirm. Retrained variants use three seeds with the same training data, budget, and model-selection protocol; inference-time switches use fixed trained networks. We also report the flying-point rate (Fly): among valid rays whose $5\times5$ ground-truth window spans more than 3~m, the fraction of predictions that lie between the local minimum and maximum ranges and differ from the ground truth by more than 1~m.
\begin{table}[!tb]
\centering
\caption{Component ablations on PAI-Confirm, reported as variant minus full STAR (F1, Recall, and Fly in percentage points; CD and RMSE in m). $V_1$: sampling disagreement; $V_2$: temporal image evidence. Fixed rule replaces the learned scorer with the fixed evidence rule; argmax only keeps the learned scores and removes all later selection steps.}
\label{tab:star_component_ablation}
\begingroup
\small
\setlength{\tabcolsep}{2.5pt}
\renewcommand{\arraystretch}{1.0}
\begin{tabular}{@{}lrrrrr@{}}
\toprule
Variant
& $\Delta$CD $\downarrow$
& $\Delta$F1 $\uparrow$
& $\Delta$Recall $\uparrow$
& $\Delta$RMSE $\downarrow$
& $\Delta$Fly $\downarrow$ \\
\midrule
\multicolumn{6}{@{}l}{\textit{Retrained variants}} \\
w/o S & $+0.092$ & $-2.87$ & $-2.49$ & $+0.25$ & $+0.04$ \\
w/o I & $+0.010$ & $-0.50$ & $-1.10$ & $+0.12$ & $-0.03$ \\
w/o B & $+0.026$ & $-1.15$ & $-0.49$ & $+0.37$ & $-1.82$ \\
w/o $V_2$ & $+0.078$ & $-2.96$ & $-4.10$ & $+0.28$ & $-0.39$ \\
w/o $V_1$ & $+0.012$ & $-0.31$ & $+0.12$ & $+0.06$ & $-0.22$ \\
3 cameras only & $+0.031$ & $-1.19$ & $-1.57$ & $+0.22$ & $-0.21$ \\
\midrule
\multicolumn{6}{@{}l}{\textit{Fixed networks: inference-time switches}} \\
Permuted $V_2$ & $+0.059$ & $-2.51$ & $-4.13$ & $+0.44$ & $-1.12$ \\
Fixed rule & $+0.144$ & $-4.72$ & $-5.32$ & $+0.76$ & $-0.01$ \\
Argmax only & $+0.004$ & $-0.22$ & $-0.12$ & $-0.30$ & $+1.65$ \\
w/o risk & $-0.002$ & $+0.27$ & $-0.03$ & $-0.28$ & $+2.29$ \\
w/o smoothing & $-0.004$ & $+0.08$ & $-0.06$ & $+0.04$ & $-0.21$ \\
w/o far-range & $+0.022$ & $-0.66$ & $-0.19$ & $+0.01$ & $+0.06$ \\
\bottomrule
\end{tabular}
\endgroup
\end{table}

\StarPara{Complementarity of range hypotheses.}
Removing the second sample $S$, the image-depth candidate $I$, or the residual-refined candidate $B$ reduces recall by 2.49, 1.10, and 0.49 percentage points and increases CD (Table~\ref{tab:star_component_ablation}), so the sources are complementary. Removing $B$ lowers Fly by 1.82 points but raises RMSE by 0.37~m.

\StarPara{Effectiveness of observational verification.}
Replacing the learned scorer with a fixed evidence rule raises CD by 0.144~m and lowers F1 and recall by 4.72 and 5.32 points (Table~\ref{tab:star_component_ablation}). Temporal evidence $V_2$ matters most: removing it or permuting it across rays reduces recall by 4.10 and 4.13 points. Restricting observations to the three conditioning cameras reduces recall by 1.57 points. Removing sampling disagreement $V_1$ leaves recall nearly unchanged but slightly lowers F1 and raises CD.

\StarPara{Risk-aware selection and refinement.}
Taking only the argmax of the scores already yields almost all of the accuracy gain: relative to full STAR, it changes recall and CD by only $-0.12$ points and $+0.004$~m, but raises Fly by 1.65 points and lowers RMSE by 0.30~m. Removing the risk term alone has a similar effect (Fly $+2.29$ points, RMSE $-0.28$~m), so the later steps suppress boundary artifacts at the cost of higher radial RMSE. Removing the far-range stage lowers F1 by 0.66 points and raises CD by 0.022~m.

\subsection{Generalization Results}\label{sec:general}

\begin{table}[!tb]
\centering
\caption{Generalization and adaptation. Each + STAR row rectifies the unrectified baseline directly above it. Recall and F1 are in \%; CD and RMSE are in m.}
\label{tab:star_generalization}
\begingroup
\small
\setlength{\tabcolsep}{4.5pt}
\renewcommand{\arraystretch}{1.0}
\begin{tabular}{lcccc}
\toprule
Setting & CD$\downarrow$ & F1$\uparrow$ & Recall$\uparrow$ & RMSE$\downarrow$ \\
\midrule
\multicolumn{5}{l}{\textit{(a) Cross-dataset and cross-generator generalization}} \\
\midrule
nuScenes, held-out & 1.455 & 62.44 & 36.29 & 9.44 \\
\quad + STAR & \textbf{1.304} & \textbf{67.47} & \textbf{39.26} & \textbf{8.42} \\
\cmidrule{1-5}
LiDM, camera FoV & 0.603 & 83.86 & 55.46 & 5.19 \\
\quad + CAE Verifier& \textbf{0.489} & \textbf{87.05} & \textbf{60.40} & \textbf{5.02} \\
\cmidrule{1-5}
LiDM, full scan & 0.709 & 82.52 & 50.27 & 5.51 \\
\quad + CAE Verifier& \textbf{0.682} & \textbf{83.19} & \textbf{51.34} & \textbf{5.47} \\
\cmidrule{1-5}
T2LDM++ & 0.436 & 89.43 & 64.40 & 2.31 \\
\quad + STAR & \textbf{0.409} & \textbf{90.87} & \textbf{64.68} & \textbf{2.17} \\
\midrule
\multicolumn{5}{l}{\textit{(b) Transfer across Sampling Budgets and Driving Conditions}} \\
\midrule
35-step Cosmos & 0.943 & 74.94 & 37.02 & 9.69 \\
\quad + STAR & \textbf{0.753} & \textbf{80.63} & \textbf{41.96} & \textbf{8.85} \\
\cmidrule{1-5}
Germany & 0.919 & 74.41 & 32.02 & 10.39 \\
\quad + STAR & \textbf{0.772} & \textbf{79.35} & \textbf{37.39} & \textbf{9.85} \\
\cmidrule{1-5}
Spain & 0.886 & 75.41 & 35.65 & 9.29 \\
\quad + STAR & \textbf{0.747} & \textbf{79.70} & \textbf{40.47} & \textbf{8.75} \\
\cmidrule{1-5}
Night & 0.928 & 73.95 & 34.50 & 10.42 \\
\quad + STAR & \textbf{0.772} & \textbf{79.10} & \textbf{40.05} & \textbf{10.03} \\
\cmidrule{1-5}
Day & 0.889 & 75.57 & 34.87 & 9.87 \\
\quad + STAR & \textbf{0.755} & \textbf{80.57} & \textbf{40.86} & \textbf{9.34} \\
\bottomrule
\end{tabular}
\endgroup
\end{table}

\begin{figure}[!t]
    \centering
    \includegraphics[width=1\linewidth]{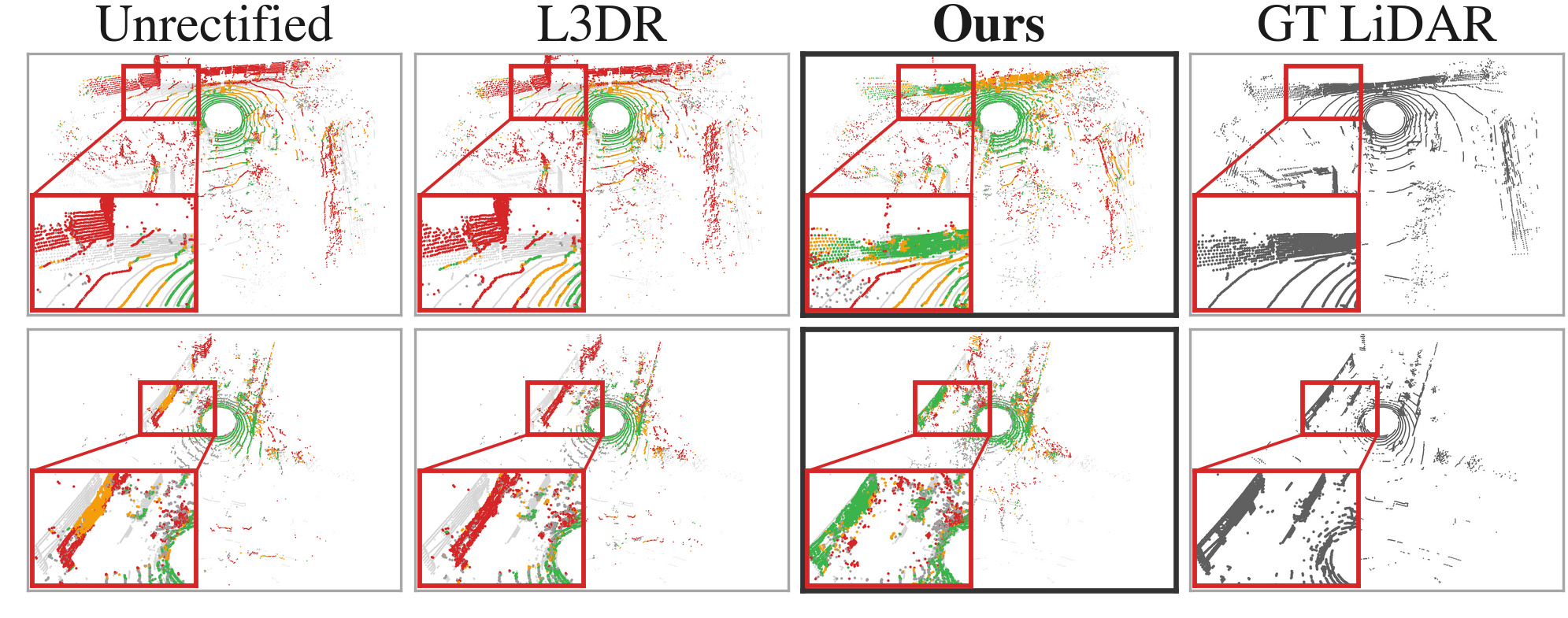}
    \caption{\textbf{Cross-Dataset Adaptation on nuScenes.} Both the generator and STAR are adapted to nuScenes. Colors follow Fig.~\ref{fig:qualitative}.}
    \label{fig:gen_nus}
\end{figure}
\StarPara{Cross-Dataset Generalization.}
On nuScenes, we fine-tune the generator for 7,500 steps and then freeze it. We retrain STAR with the pinhole camera model using the same architecture as on PAI. Comparing the same generated scans before and after rectification, STAR improves all four metrics on 119 held-out scenes, reducing CD by 10.4\% and raising ray recall by 2.97 percentage points (Table~\ref{tab:star_generalization}(a) and Fig.~\ref{fig:gen_nus}). 

\StarPara{Cross-Generator Generalization.}
After retraining on T2LDM++ outputs~\cite{qu2026t2ldmpp}, STAR improves CD, F1, and RMSE on 76 held-out scenes. The recall gain is only 0.28 percentage points and is not statistically significant. LiDM~\cite{ran2024lidm} outputs 64-beam range images that do not fit the input of STAR's trained networks, so we use only the photometric branch of the CAE verifier: each ray takes the candidate with the highest ZNCC among four samples and their median, and falls back to the median without sufficient image evidence. Across all six KITTI-360 sequences~\cite{liao2023kitti360}, this raises ray recall over the aligned four-sample median by 4.94 percentage points within the camera field of view and by 1.07 points across the full scan.

\StarPara{Transfer across Sampling Budgets and Driving Conditions.}
The same PAI-trained rectifier improves all four metrics in every transfer setting (Table~\ref{tab:star_generalization}). On 35-step Cosmos scans, it reduces CD from 0.943 to 0.753~m, showing that a longer sampling schedule still leaves room for geometric correction. 
The rectifier also achieves improvement across different locations (Germany and Spain) and lighting conditions (Night and Day). These results demonstrate its robustness across the tested settings.

\begin{table}[!t]
\centering
\caption{Camera-count generalization on PAI-Confirm. A single trained six-camera rectifier is evaluated on camera subsets without retraining; input cameras are the three original cameras plus the listed auxiliary ones. $c_3$, $c_4$, $c_5$: cross-left, cross-right, and rear-tele cameras. Recall and F1 are in \%; CD and RMSE are in m.}
\label{tab:star_camera_counts}
\begingroup
\footnotesize
\setlength{\tabcolsep}{3.5pt}
\renewcommand{\arraystretch}{1.0}
\begin{tabular}{llcccc}
\toprule
Input cameras& Auxiliary cameras & CD$\downarrow$ & F1$\uparrow$ & Recall$\uparrow$ & RMSE$\downarrow$ \\
\midrule
Unrectified $R$ & -- & 0.897 & 75.60 & 35.58 & 9.74 \\
\midrule
3 cameras & None & 0.781 & 79.15 & 39.46 & 9.30 \\
\midrule
4 cameras & $c_3$ & 0.765 & 79.81 & 40.27 & 9.20 \\
4 cameras & $c_4$ & 0.766 & 79.67 & 40.25 & 9.18 \\
4 cameras & $c_5$ & 0.780 & 79.19 & 39.53 & 9.30 \\
\midrule
5 cameras & $c_3,c_4$ & 0.748 & 80.44 & 41.09 & 9.08 \\
5 cameras & $c_3,c_5$ & 0.764 & 79.84 & 40.34 & 9.19 \\
5 cameras & $c_4,c_5$ & 0.766 & 79.71 & 40.32 & 9.17 \\
\midrule
6 cameras & $c_3,c_4,c_5$ & \textbf{0.747} & \textbf{80.47} & \textbf{41.17} & \textbf{9.06} \\
\bottomrule
\end{tabular}
\endgroup
\end{table}

\begin{figure}[!t]
    \centering
    \includegraphics[width=1\linewidth]{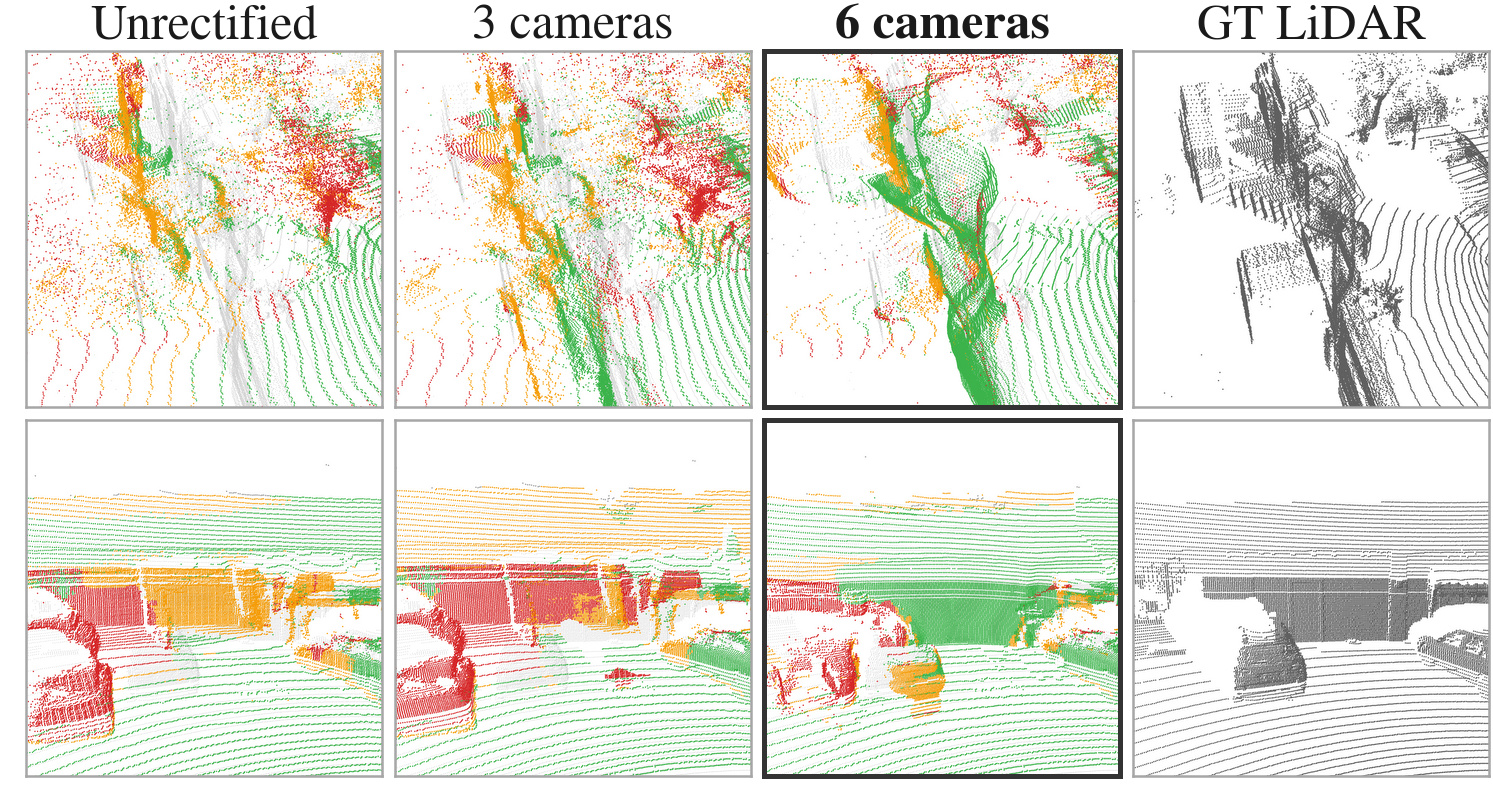}
    \caption{\textbf{Additional Camera Views.} PAI scenes rectified with the three  original conditioning cameras and with three additional camera views. Colors follow Fig.~\ref{fig:qualitative}.}
    \label{fig:camera_count}
\end{figure}
\StarPara{Camera Count Generalization.} With the rectifier weights fixed, increasing the number of input cameras from three to six improves all four metrics, raising ray recall by 1.71 percentage points and lowering RMSE by 0.24~m, as shown in Table~\ref{tab:star_camera_counts} and Fig.~\ref{fig:camera_count}. Meanwhile, the results show that the wider cross views ($c_3,c_4$) provide greater benefits than the narrow rear-tele view.

\section{Conclusion}\label{sec:conclusion}

\textit{STAR} rectifies Camera-to-LiDAR generation with observations from any number and type of calibrated cameras, without updating the generator during rectification.
For each ray, it proposes several range hypotheses, scores each independently against image evidence, and selects one under a geometric risk penalty, while preserving the original return mask and ray directions.
Having only 6.37M trainable parameters, STAR achieves the lowest CD and the highest F1 and ray recall among the compared methods on both PAI benchmarks, and improves all four metrics after adaptation to nuScenes. 
Although some baselines achieve lower RMSE, STAR provides better overall geometric consistency under the evaluated metrics.

\StarPara{Acknowledgments.} This work was supported by a collaborative project between China Mobile Beijing and Tsinghua University (Project No.~R26302710CA9008).

{
    \small
    \bibliographystyle{ieeenat_fullname}
    \bibliography{refs}
}

\clearpage
\maketitlesupplementary
\makeatletter\setlength{\@dblfptop}{0pt}\setlength{\@fptop}{0pt}\makeatother
\setcounter{dbltopnumber}{3}\renewcommand{\dbltopfraction}{0.85}
\appendix
\setcounter{table}{0}\renewcommand{\thetable}{S\arabic{table}}
\setcounter{figure}{0}\renewcommand{\thefigure}{S\arabic{figure}}
\setcounter{algorithm}{0}\renewcommand{\thealgorithm}{S\arabic{algorithm}}
\setcounter{equation}{0}\renewcommand{\theequation}{S\arabic{equation}}

This is the supplementary material for the paper ``STAR: Seeing Through Any Rig for Camera-to-LiDAR Rectification''. We organize the content as follows:

\noindent \ref{app:protocol} - Data Splits and Experimental Protocol\\
\ref{app:method} - Method Details and Hyperparameters\\
\ref{app:training} - Network Architectures and Training Details\\
\ref{app:baselines} - Metrics and Baseline Implementations\\
\ref{app:cand} - Analysis and Ablations\\
\ref{app:robust} - Robustness and Generalization\\
\ref{app:cost} - Computational Cost\\
\ref{app:more} - Additional Results\\
\ref{app:vis} - Limitations and Future Work

Unless stated otherwise, STAR results are averaged per sample over three independently trained chains (seeds 0--2), recall and F1 are in \%, and CD and RMSE are in m.

\section{Data Splits and Experimental Protocol}
\label{app:protocol}

\subsection{PAI Data}

\noindent\textbf{PAI splits.}
Table~\ref{tab:supp_splits} lists the PAI splits. The development split has one frame per clip and two generator samples per frame, and each sample serves as the other's second sample. We used Interim-A and Interim-B while developing the method, but never to select a checkpoint, threshold, or switch. PAI-Confirm and PAI-500 were evaluated once, after all networks, thresholds, and selections had been frozen and the file checksums recorded.

\begin{table}[h]
\centering
\caption{PAI splits. Frame indices refer to the 10~Hz LiDAR timeline.}
\label{tab:supp_splits}
\footnotesize
\setlength{\tabcolsep}{3pt}
\begin{tabular}{@{}lrrp{0.27\columnwidth}rl@{}}
\toprule
Split & Clips & Frames & Frame indices & Samples & Use \\
\midrule
Train & 64 & 10 or 2 & 16 clips: 0, 20, \dots, 180; 48 clips: 20, 160 & 256 & training \\
Development & 10 & 1 & 0 (2 samples) & 20 & selection \\
Interim-A & 10 & 5 & 0/40/80/120/160 & 50 & interim \\
Interim-B & 30 & 2 & 40/140 & 60 & interim \\
PAI-Confirm & 40 & 2 & 40/140 & 80 & final, once \\
PAI-500 & 500 & 1 & middle frame & 500 & final, once \\
\bottomrule
\end{tabular}
\end{table}

\noindent\textbf{Generation.}
All PAI scans are generated by the official Cosmos-Drive-Dreams LiDAR generator with 10-step DDIM. STAR uses seeds 0 and 1, and Kmed4 uses seeds 0--3. Every method that reuses the seed-0 scan keeps its return mask $\mathcal V_0$, so the number of returned points stays the same.

\subsection{Model Selection}

We select every checkpoint, threshold, and switch on the development split, using the rules in Table~\ref{tab:supp_selrules}. The refiner ranks checkpoints by net corrected rays, that is, rays fixed minus rays broken. The other modules rank by ray recall. If two settings score the same, we keep the one evaluated first. The risk network is selected in two steps, both under the risk rule. First, its checkpoint (evaluated every 500 steps) is chosen together with a provisional risk weight $w\in\{0,0.1,0.2,0.3,0.5,1,2\}$. With that checkpoint fixed, we then choose $w\in\{0,0.1,0.2,0.3,0.5,1\}$ and the smoothing switch. Table~\ref{tab:supp_select} lists the resulting selections.

\begin{table}[h]
\centering
\caption{Development-split selection rules. Constraints compare a setting with the module's reference output. $R$: unrectified scan; $B$: residual-refined scan; Fly: flying-point rate.}
\label{tab:supp_selrules}
\footnotesize
\setlength{\tabcolsep}{3pt}
\begin{tabular}{@{}>{\raggedright\arraybackslash}p{0.15\columnwidth}>{\raggedright\arraybackslash}p{0.19\columnwidth}>{\raggedright\arraybackslash}p{0.33\columnwidth}>{\raggedright\arraybackslash}p{0.23\columnwidth}@{}}
\toprule
Module & Reference & Constraints & If no setting qualifies \\
\midrule
Refiner & $R$ & F1 $\ge$, CD $\le$ & highest net corrected rays \\
Scorer & $B$ & F1 $\ge$, CD $\le$, recall $>$ & keep $B$ \\
Far head & core selection & F1 $\ge$, CD $\le$, recall $>$ & keep core selection \\
Risk, $w$, smoothing & $R$ & F1 $\ge$, CD $\le$, Fly $\le$, roughness $\le$ & highest recall with Fly $\le R$ \\
\bottomrule
\end{tabular}
\end{table}

\begin{table}[h]
\centering
\caption{Development-split selections for the three training chains. Steps are training iterations. The unrectified scan has recall 34.30\%.}
\label{tab:supp_select}
\footnotesize
\setlength{\tabcolsep}{2.6pt}
\begin{tabular}{@{}lrrrrrcr@{}}
\toprule
Chain & Refiner & Scorer & Far head & Risk & $w$ & Smooth & Recall \\
\midrule
Seed 0 & 250 & 2500 & 3000 & 1000 & 0.5 & on & 38.80 \\
Seed 1 & 250 & 2500 & 1000 & 2500 & 0.3 & on & 38.91 \\
Seed 2 & 500 & 2250 & 750 & 2000 & 0.3 & off & 38.65 \\
\bottomrule
\end{tabular}
\end{table}

\subsection{Statistical Analysis}

We average paired differences within each independent unit. On PAI the unit is the clip, also in the Germany, Spain, night, and day subsets. On nuScenes and T2LDM++ it is the scene, and on KITTI-360 it is the sequence (six units of 60 frames each). The 95\% confidence intervals (CIs) are percentile intervals from 10,000 bootstrap resamples of these units, with random seed 0. For multi-seed methods, we first average over seeds for each sample and then resample. The CIs therefore reflect data sampling for the fixed trained chains. Sec.~\ref{app:training} reports the variation across training seeds.

\subsection{Other Datasets}

\noindent\textbf{nuScenes.}
Table~\ref{tab:supp_nus_splits} lists the five disjoint scene sets. We split the 103 STAR scenes by driving log into 87 training and 16 selection scenes. All STAR checkpoints, thresholds, and switches are selected on the selection scenes with the rules above. The generator is fine-tuned for a fixed 7,500 steps, and we use its final checkpoint. After STAR was frozen, we used the 31 development scenes as a sanity check. The 119 held-out scenes are evaluated once. The nuScenes STAR results are averaged over three independently trained STAR runs.

\noindent\textbf{Germany, Spain, night, and day.}
Each subset has 20 clips. We evaluate them with the frozen rectifier trained on US data.

\noindent\textbf{T2LDM++.}
We use the released nuScenes camera-conditioned checkpoint (400k iterations) and keep it frozen. It is conditioned on the CAM\_FRONT keyframe image and sampled with 64 DDPM steps. Its output is a $32\times192$ range image over the front camera's field of view (elevation $-25^\circ$ to $3^\circ$), with ranges in $[0.01,50]$~m. Scenes come from nuScenes v1.0-test and are split by driving log into 64 training, 10 development, and 76 held-out scenes. Training uses 256 samples with the PAI structure (16 scenes $\times$ 10 keyframes and 48 scenes $\times$ 2 keyframes). Development uses 10 scenes $\times$ 2 samples, and evaluation uses keyframes 8 and 28 (152 samples). We retrain the complete pipeline with the same architecture, losses, budget, and selection rules. Only the data interface changes: the ray grid, a pinhole camera model with images upsampled to $1920\times1080$, nuScenes ego poses, and the range bounds. All six cameras provide evidence, and the far-range modules act only beyond 40~m.

\noindent\textbf{KITTI-360/LiDM.}
We use six sequences (0000, 0004, 0005, 0006, 0009, 0010) of 60 frames each. All of them are in LiDM's camera-conditioned training set.

\begin{table*}[t]
\centering
\caption{Fixed settings of STAR. Ranges are distances from the LiDAR origin; $k$ indexes 10~Hz frame offsets.}
\label{tab:supp_hparams}
\footnotesize
\setlength{\tabcolsep}{4pt}
\begin{tabular}{@{}llp{0.62\textwidth}@{}}
\toprule
Stage & Item & Setting \\
\midrule
Range grid & resolution, interval & $128\times1792$ rays; valid range $[r_{\min},r_{\max}]=[6.5,90]$~m \\
\midrule
Image depth & model, input & Depth Anything V2-Small (relative), official $518\times924$ input, six cameras \\
 & scale fit & per camera, $1/d=aD+b$ with $d$ the distance from the camera center along the pixel ray; RANSAC with 300 iterations and 10\% relative inlier threshold, then least squares on inliers; anchors = projected points of $R$ \\
 & ray assignment & back-projection through the calibrated camera model; nearest ray cell within half a cell spacing; nearest surface across all cameras; the LiDAR range of the back-projected point is kept \\
\midrule
Evidence $V_2$ & observations & same camera at offsets $k=1,2,3$ (0.1--0.3~s); ego-motion interpolated at each camera's timestamp; at most 18 observations \\
 & patch & $11\times11$ ZNCC on full-resolution ($1920\times1080$) grayscale images \\
 & features & mean ZNCC $\times$ validity, observation count$/18$, ZNCC difference to $d^B$, texture (reference-patch std.), pixel separation of hypotheses in neighbor views \\
Evidence $V_1$ & features & return flags of $R$/$S$ (both, only $R$, only $S$) and $|d^R-d^S|/30$ on rays where both return \\
\midrule
Selection & margin, risk & margin $\delta=0.05$; $w\in\{0,0.1,0.2,0.3,0.5,1\}$ \\
 & smoothing & $9\times9$ average of each candidate's margins over neighbors where it is available and whose $d^R$ lies within $\max(1\,\mathrm m,5\%)$ of the center, normalized by their number; unavailable candidates are never selected \\
\midrule
Far search & scope & rays with a core candidate in $[40,80]$~m or a reference decision $\ge40$~m \\
 & interval & $[0.85\min,1.15\max]$ of candidates in $[30,90]$~m, clipped to $[20,90]$~m \\
 & views & same-camera frames at $k\in\{\pm1,\pm3,\pm6,\pm10,\pm15\}$ (within $\pm1.5$~s); the three views with the largest pixel shift per meter \\
 & search & 40 coarse ranges uniform in range; mean $11\times11$ ZNCC over $\ge2$ valid views; local maxima include the interval ends; refine the two best by $\pm2$~m at 0.5~m steps; peaks never averaged \\
 & eligibility & reference range $\ge40$~m; at least one peak found; best ranges from the short-baseline group (two views, $|k|\le3$) and the long-baseline views ($|k|\ge6$) agree within $\max(2\,\mathrm m,0.05\,d^F)$, checked when both groups return a range \\
\midrule
Plane & neighbors & $7\times7$ window without the center; gates $|d_j-d_i|<\max(0.5\,\mathrm m,0.03\,d_i)$ on $d^{(2)}$ and the same form on $d^R$; skip if the two gated sets have Jaccard index $<0.8$ \\
refinement & support & both gates; $\ge20$ rays and $\ge70\%$ of valid window rays \\
 & fit & PCA plane with eigenvalues $\lambda_{\min}\le\lambda_{\mathrm{mid}}\le\lambda_{\max}$ and $\mathrm{rms}=\sqrt{\lambda_{\min}}$; one trim pass (residual $<\max(2.5\,\mathrm{rms},1\,\mathrm{cm})$), refit; skip if $>20\%$ trimmed, $<20$ kept, rms $\ge\max(5\,\mathrm{cm},0.0025\,d_i)$, $\lambda_{\mathrm{mid}}/\lambda_{\max}<0.02$, or the normal changes by $>10^\circ$ between the initial and trimmed fits \\
 & intersection & with $n_s$ kept points, skip if $|\mathbf n^\top\mathbf u|<0.1$, $\mathrm{rms}/(\sqrt{n_s}\,|\mathbf n^\top\mathbf u|)\ge2$~cm, the intersection is farther from the centroid than $1.2\times$ the support radius (largest distance of a kept point from the centroid), or the move is $>0.1$~m \\
\bottomrule
\end{tabular}
\end{table*}

\begin{table}[t]
\centering
\caption{nuScenes scene sets. All sets are disjoint; ``mid'' is the middle keyframe of a scene.}
\label{tab:supp_nus_splits}
\footnotesize
\setlength{\tabcolsep}{3pt}
\begin{tabular}{@{}lrp{0.5\columnwidth}@{}}
\toprule
Set & Scenes & Use \\
\midrule
Generator fine-tuning & 597 & generator only (all frames) \\
STAR training & 87 & STAR networks (3 keyframes per scene) \\
STAR selection & 16 & all STAR selection (mid, 2 samples) \\
Development & 31 & sanity check after freezing (mid) \\
Held-out & 119 & final evaluation, once (keyframes 8 and 28) \\
\bottomrule
\end{tabular}
\end{table}

\section{Method Details and Hyperparameters}
\label{app:method}

Algorithm~\ref{alg:supp_algo} summarizes inference and Table~\ref{tab:supp_hparams} lists all fixed settings.

\begin{algorithm}[t]
\caption{Inference procedure of STAR.}
\label{alg:supp_algo}
\footnotesize\raggedright
\begin{algorithmic}[1]
\Require generated scans $R$ (seed 0) and $S$ (seed 1); six cameras with temporal frames; calibration and ego-motion
\Ensure rectified ranges $\hat d_i$ for $i\in\mathcal V_0$
\State $d^B\gets\operatorname{clip}(d^R+\Delta d,6.5,90)$ \Comment{residual refiner}
\State $d^I\gets$ image depth: per-camera scale fit to projected $R$ points, back-projection, ray assignment
\State $V_1\gets$ evidence from $R$ vs.\ $S$; \ $V_2\gets$ temporal ZNCC for $d^R,d^S,d^B,d^I$
\State $q_{i,k}\gets$ scorer: independent scores for the four core candidates
\State $k^{\mathrm{ref}}_i\gets$ reference decision: stage-1 selection with $w=0$ and no smoothing
\State $d^F\gets$ far search on in-scope rays
\State $q^{\mathrm{ref}}_i,\,q^F_i\gets$ far head on eligible rays, for the reference range and $d^F$
\State $\rho_{i,k}\gets$ risk network for the core candidates and $d^F$
\State $d^{(1)}\gets$ stage 1: margins $m_{i,k}$, optional range-consistent smoothing, discrete selection
\State $d^{(2)}\gets d^{(1)}$ \Comment{stage 2}
\ForAll{eligible $i$ whose stage-1 choice equals $k^{\mathrm{ref}}_i$}
  \State $M_i\gets(q^F_i-q^{\mathrm{ref}}_i)-w(\rho^F_i-\rho^{\mathrm{ref}}_i)$
  \If{$M_i>\delta$} $d^{(2)}_i\gets d^F_i$ \EndIf
\EndFor
\State $\hat d\gets$ plane refinement of $d^{(2)}$: single pass, along-ray moves $\le0.1$~m
\State \Return $\hat d$
\end{algorithmic}
\end{algorithm}

\noindent\textbf{Image-derived candidate.}
Depth Anything V2 runs on the original images, without undistortion or reprojection. On PAI these are the f-theta fisheye images. On nuScenes they are the pinhole images, upsampled from $1600\times900$ to $1920\times1080$ with correspondingly scaled intrinsics. We treat its output $D$ as an affine-invariant inverse distance. For each camera, we fit $1/d=aD+b$ to anchors, the projected points of $R$, where $d$ is the distance from the camera center along the pixel ray. A camera with fewer than 50 anchors is skipped. Each pixel is then placed at $d\,\hat{\mathbf r}$ along its calibrated unit ray, transformed into the LiDAR frame, and assigned to the nearest ray cell within half a cell spacing. Its distance from the LiDAR origin gives the range. When several pixels from any camera fall on the same ray, the nearest range is kept. Pixels with $aD+b\le0$ or a LiDAR range outside $[r_{\min},r_{\max}]$ are discarded. A ray that receives no pixel has no image-depth candidate. Anchors are not filtered for occlusion. The inlier fraction and fit residual of each camera are scorer inputs.

\begin{figure*}[t]
\centering
\includegraphics[width=\textwidth]{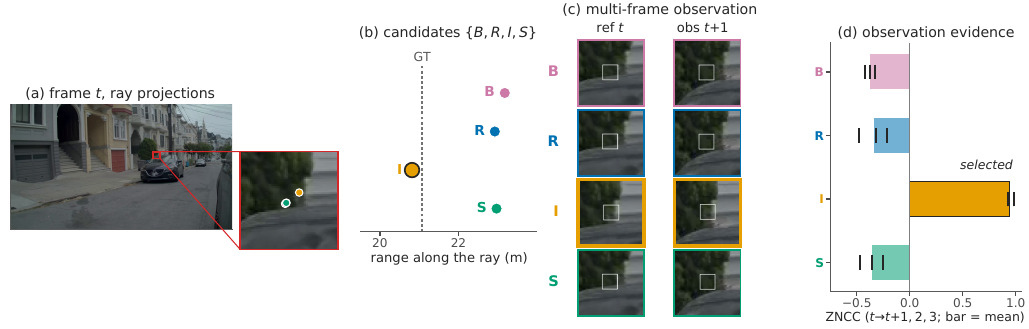}
\caption{Observation-based verification on one development-split ray. (a) Candidate projections at frame $t$. (b) Candidate ranges; the dashed line is the reference range. (c) Neighborhoods at $t$ and $t{+}1$; white boxes are the $11\times11$ ZNCC windows. (d) ZNCC of the three valid observations (ticks) and their mean (bars).}
\label{fig:supp_mech}
\end{figure*}

\noindent\textbf{Observation evidence.}
We compute temporal ZNCC for all four core hypotheses. An observation is valid when the hypothesis lies in front of the camera and its $11\times11$ patch falls entirely inside both the reference and the subsequent image. Validity depends only on geometry. The scorer receives the patch texture and the observation count as inputs. ZNCC adds $10^{-6}$ to its denominator, so a zero-variance patch scores zero. A hypothesis with no valid observation gets zero support and a count of zero. Figure~\ref{fig:supp_mech} shows one development-split ray. At the reference time, $B$, $R$, and $S$ project to nearly the same pixel. In later frames they diverge, and only the image-derived hypothesis stays photometrically consistent.

\noindent\textbf{Selection.}
Margins are measured relative to $B$. Under smoothing, each neighbor contributes its preference over its own default. Every ray with a generated return keeps one available candidate, since $B$ and $R$ are always available. Without smoothing, another candidate replaces $B$ only if its risk-adjusted score exceeds that of $B$ by more than $\delta$. With smoothing, the ray takes the candidate with the largest smoothed margin.

\noindent\textbf{Far-range replacement.}
The reference decision is the stage-1 selection without the risk penalty or smoothing. Rays whose short- and long-baseline estimates disagree are left unchanged. Rays outside the eligible set keep the stage-1 output.

\noindent\textbf{Plane refinement.}
All targets are computed from $d^{(2)}$ and written at once. The center ray is excluded from its own fit.

\section{Network Architectures and Training Details}
\label{app:training}

\subsection{Network Architectures}

\noindent\textbf{Residual refiner.}
The input has six channels: $d^R/30$, return validity, $\sin$ and $\cos$ of the ray azimuth, elevation$/0.5$, and a constant. The network is a three-level U-Net with 48, 96, and 192 channels at full, $1/2$, and $1/4$ resolution. Each residual block has two $3\times3$ convolutions with GroupNorm (eight groups) and SiLU. The encoder uses two, two, and three blocks per level, and the decoder uses one. Downsampling uses stride-2 $3\times3$ convolutions. Upsampling uses nearest-neighbor interpolation, skip concatenation, and a $3\times3$ convolution. All convolutions use zero padding, including at the left and right borders. A zero-initialized $1\times1$ head predicts $\Delta d_i$ in units of 30~m, so the initial output equals $R$. The loss is a smooth-$\ell_1$ loss on ranges divided by 30~m, with its transition at 1~m. It is averaged over rays in $\mathcal V_0$ that have a reference return. Rays without a reference return get no loss, but they are still refined and clipped at inference.

\noindent\textbf{Candidate scorer.}
The scorer uses the same U-Net trunk with 48 input channels. Six are the base channels, computed from $d^B$. Fifteen describe $d^I$ and four neighboring $d^B$ values, which are inputs only: for each such value $c$, they give its availability, $(c-d^B)/30$, and $c/30$. Three measure image-depth quality: the median relative fit residual, the inlier fraction, and $\log(1+$pixel count$)$. One is $(d^R-d^B)/30$, and four are $V_1$ channels. The remaining 19 are seven $V_2$ channels for $d^B$ and $d^I$, $d^R/30$ with four $V_2$ channels for $d^R$, and the availability, $(d^S-d^B)/30$, and $d^S/30$ of $d^S$ with its four $V_2$ channels.

The four output heads are zero-initialized, with biases of $+2$ for the default and $-2$ for the others, so training starts from the default output. Checkpoints are evaluated every 250 steps. The loss is $\sum_{k=1}^{4}|\mathcal A_k|^{-1}\sum_{i\in\mathcal A_k}\operatorname{BCE}(q_{i,k},y_{i,k})$. Here $\mathcal A_k$ contains the training rays on which candidate $k$ is available, and $y_{i,k}=1$ when a reference return exists and the candidate is within 1~m of it. No class weights are used.

\noindent\textbf{Risk network.}
Each candidate gets 15 neighborhood features that use no ground truth, plus a candidate indicator. The features come from a $5\times5$ window of the four core hypotheses, which gives up to 100 ranges. Unavailable entries are excluded. The 10\% and 90\% quantiles of the remaining ranges define a near layer $n$ and a far layer $f$, both zero when no range remains.

For candidate $c$, four features use the two layers: $(c-n)/\max(f-n,0.5)$ clipped to $[-1,2]$, $\log(1+|c-n|)$, $\log(1+|f-c|)$, and $\log(1+f-n)$. A flag marks $n+1<c<f-1$ with $f-n>3$~m. Two features give the shares of the pool and of the candidate's own $3\times3$ window within $\max(1\,\mathrm m,0.03c)$. One is $\log(1+10\,\mathrm{rms})$ of its own $5\times5$ plane fit, zero with fewer than six points. Four are $\log(1+|c-d_k|)$ to the four center hypotheses, zero if unavailable. The last three are $c/30$, the normalized row index, and availability. All 15 are zero for an unavailable candidate.

A candidate is labeled a flying point when the ray has a reference return, the valid reference ranges in its $5\times5$ window span more than 3~m, $g_{\min}+1<c<g_{\max}-1$, and $|c-d^{\mathrm{gt}}|>1$, all in meters. All other available candidates on $\mathcal V_0$ are negatives, including those on rays without a reference return.

The network has four $3\times3$ convolutions with 32 channels, dilations 1, 2, 4, and 1, and ReLU, followed by a $1\times1$ output. A one-hot candidate indicator lets one network serve all candidates, and a sigmoid gives $\rho_{i,k}$. The loss is unweighted binary cross-entropy over available candidates on $\mathcal V_0$. It is averaged within each frame and then over the four frames of a batch.

\noindent\textbf{Far-range head.}
The far-range head is an MLP with two hidden layers of 128 units and ReLU. It has two outputs, one for the reference range $d^{\mathrm{ref}}$ and one for $d^F$, and a sigmoid turns them into the scores $q^{\mathrm{ref}}$ and $q^F$ of Algorithm~\ref{alg:supp_algo}. The output layer is zero-initialized with biases $+2$ and $-2$. The 39 inputs are standardized with training-set statistics, and the terms of an unavailable group are zero.

Four inputs are range terms: $d^{\mathrm{ref}}/30$, $d^F/30$, and their signed and absolute differences divided by 30. Nine describe the reference decision: its source as four one-hot channels, its four core scores, and its margin. The search contributes nine more: peak ZNCC, prominence, contrast, view consistency, valid views$/3$, pixel shift per meter clipped to 8 and divided by 8, texture, the ZNCC of $d^{\mathrm{ref}}$ in the same views, and its difference from the peak. Prominence is the peak minus the best score of the other peak, or minus the coarse median when there is one peak. Contrast is the peak minus the coarse median. View consistency is the share of the chosen views whose own best range is within 1~m of $d^F$.

Eight short-baseline terms give its availability, its best range$/30$ and the ZNCC there, the ZNCC of $d^{\mathrm{ref}}$ and of $d^F$, the difference of these two, and the distances from the best range to $d^F$ and $d^{\mathrm{ref}}$ divided by 30. Two long-baseline terms give its availability and the distance from its best range to $d^F$ divided by 30. Four second-peak terms give its availability, its distances to $d^F$ and $d^{\mathrm{ref}}$ divided by 30, and the width of the contiguous coarse span within 0.05 of the peak, in units of 10~m. The last three inputs are the normalized row and the sine and cosine of the column angle.

Training samples are the eligible rays (Table~\ref{tab:supp_hparams}) of the training frames. For each of the two ranges, the target is one when a reference return exists and the range is within 1~m of it. The loss is the sum of the two binary cross-entropy terms, each averaged over a batch of 16,384 rays drawn uniformly with replacement. We split the clips into two folds by clip ID. Each training clip takes its reference decision from the fold scorer trained on the other fold. Development and evaluation frames use the main scorer.

\subsection{Training Details}

\noindent\textbf{Optimization.}
Table~\ref{tab:supp_train} lists the training settings. All modules use AdamW with a constant learning rate, without warm-up, gradient clipping, or data augmentation. Each frame batch draws a clip uniformly and then one of its frames.

\noindent\textbf{Training order.}
We train the modules one after another, each with all earlier modules frozen. Nothing is fine-tuned end to end. The order is (1) the residual refiner, whose outputs $d^B$ are cached for all splits; (2) image evidence for all candidates, computed on the cached $d^B$; (3) the scorer, together with two fold scorers for cross-fitting, trained on complementary halves of the training clips; and (4) the far-range search and far-range head, using the cross-fitted reference decisions. The risk network does not depend on the scorer and is trained after step (2). Refiner, scorer, and far-head checkpoints are selected on the development split after their own stage. The risk checkpoint, risk weight, and smoothing switch are selected together at the end.

\begin{table}[h]
\centering
\caption{Training settings of the four STAR modules. All use AdamW, weight decay $10^{-4}$, and a constant learning rate. Each module is trained for the full 3,000 steps; the checkpoint used is selected on the development split (Table~\ref{tab:supp_select}).}
\label{tab:supp_train}
\footnotesize
\setlength{\tabcolsep}{3pt}
\begin{tabular}{@{}lrrrr@{}}
\toprule
 & Refiner & Scorer & Risk & Far head \\
\midrule
Parameters & 3.15~M & 3.16~M & 0.034~M & 0.022~M \\
Learning rate & $3\times10^{-4}$ & $3\times10^{-4}$ & $10^{-3}$ & $10^{-3}$ \\
Batch & 4 frames & 4 frames & 4 frames & 16,384 rays \\
Training steps & 3,000 & 3,000 & 3,000 & 3,000 \\
Checkpoint interval & 250 & 250 & 500 & 250 \\
\bottomrule
\end{tabular}
\end{table}

\noindent\textbf{Training chains.}
Each chain trains the residual refiner, scorer, far-range head, and risk network with its own seed on the same 256 training samples. Retrained ablations use the same data, fold split, budget, and selection rules. On PAI-Confirm, the three chains raise recall over the unrectified scan by 5.59, 5.44, and 5.51 percentage points. Their recall, F1, and CD are $41.09\pm0.08$, $80.71\pm0.36$, and $0.739\pm0.010$ (mean $\pm$ s.d.).

\section{Metrics and Baseline Implementations}
\label{app:baselines}

\subsection{Evaluation Metrics}

Let $\mathcal G$ be the rays with a reference return, $P$ and $G$ the predicted and reference point sets, and $e(x,Y)=\min_{y\in Y}\|x-y\|$. Both sets are formed on the $128\times1792$ ray grid. $G$ contains the 3-D points of all reference returns, and $P$ those of all rays where the method returns. For every method except N35, this is the fixed return set $\mathcal V_0$. N35 keeps its own returns. Reference and generated ranges both lie in $[6.5, 90]$~m. Then
\begin{align}
\mathrm{CD}&=\tfrac12\Big(\tfrac1{|P|}\sum_{p\in P}e(p,G)+\tfrac1{|G|}\sum_{g\in G}e(g,P)\Big),\\
\mathrm{F1}&=\tfrac{2\,\mathrm{Pr}\,\mathrm{Re}}{\mathrm{Pr}+\mathrm{Re}},\quad \mathrm{Pr}=\tfrac{|\{p:e(p,G)<1\}|}{|P|},\ \mathrm{Re}=\tfrac{|\{g:e(g,P)<1\}|}{|G|},\\
\mathrm{Recall}&=\tfrac{1}{|\mathcal G|}\textstyle\sum_{i\in\mathcal G}\mathbf 1\big[\hat d_i>0,\ |\hat d_i-d_i^{\mathrm{gt}}|<1\,\mathrm m\big].
\end{align}
RMSE is computed on rays where both the reference and the method return, that is, on $\mathcal G\cap\mathcal V_0$, or on $\mathcal G$ intersected with its own returns for N35. All metrics, including the flying-point rate, are computed per frame and then averaged. All methods and ablations are evaluated by the same evaluator from saved range maps. The flying-point rate (Fly) uses the flying-point definition of the risk labels (Sec.~\ref{app:training}). Its denominator is the rays in $\mathcal V_0$ with a reference return whose $5\times5$ reference window spans more than 3~m. Its numerator is the subset whose predicted range is a flying point. Plane roughness uses $5\times5$ windows placed every four rays. A window is used when it has at least 20 rays in $\mathcal V_0$ and at least 20 reference returns whose plane-fit RMS is below $\max(3\,\mathrm{cm},0.0015\,\bar d)$, where $\bar d$ is their mean range. The roughness of a window is the RMS distance of its predicted points to their own PCA plane. A frame's roughness is the mean over its windows.

\subsection{Baseline Implementations}

\noindent\textbf{Mean2 and Kmed4.}
Mean2 averages $R$ and $S$ where both return, and keeps $R$ elsewhere. Kmed4 takes the per-ray median of the available seed 0--3 ranges on $\mathcal V_0$.

\noindent\textbf{Matched range regression.}
This baseline uses the scorer's 48-channel input, U-Net trunk, training data, batches, optimizer, and 3,000-step budget. The four score heads are replaced with one zero-initialized output $o_i$, giving $\hat d_i=\operatorname{clip}(d^R_i+30\,o_i,6.5,90)$ on $\mathcal V_0$. Training uses the refiner's smooth-$\ell_1$ loss on rays that have a reference return. The checkpoint is selected with the scorer's rule (Table~\ref{tab:supp_selrules}), with $R$ as the reference output. If no checkpoint qualifies, the method falls back to $R$.

\noindent\textbf{L3DR.}
We follow the official Waymo SpUNet configuration and use PreciseBN on the training set. The configuration uses voxel 0.05~m, Welsch loss $\sigma=0.5$, AdamW with learning rate $2\times10^{-3}$, OneCycle, 50 epochs, no augmentation, and the last epoch. We adapt it in four ways: per-ray reference supervision, projection of the predicted 3-D offset onto each point's ray, voxel features averaged over points so that every ray receives an output, and batches of four frames instead of 60.

\noindent\textbf{L3DR + 2nd sample.}
This variant additionally takes the range and the second-sample difference as point features, and uses rotation and flip augmentation.

\noindent\textbf{ScoreDenoise.}
We use the official pretrained weights and the large-scene pipeline. The denoised positions of each point are averaged and projected onto its ray. Rays it does not cover keep $R$.

\noindent\textbf{DA3+R.}
We run Depth Anything 3 (DA3-LARGE-1.1, processing resolution 504) with known poses. It uses the six cameras at offsets $0$, $\pm3$, and $\pm6$, each remapped from f-theta to a $640\times384$ pinhole image. The horizontal FoV is $100^\circ$ for the front-wide camera and $65^\circ$ for the others. We discard pixels below the 40th confidence percentile of their view, depth-edge pixels ($|\nabla\log z|>0.05$), and points inside the ego-vehicle box. The current-frame depths are back-projected to the LiDAR frame, and each ray keeps the range and confidence of the nearest point. DA3+R replaces $R$ where this confidence is in the top quartile of the frame.

\noindent\textbf{MVS+R.}
We use a sparse plane-based MVS pipeline on $1280\times768$ pinhole remaps, with horizontal FoVs of $100^\circ$, $65^\circ$, and $28^\circ$ for the wide, standard, and tele cameras. ALIKED extracts 16k keypoints per image with a 32-pixel grid quota. LightGlue matches them to temporal views at baselines of about 1, 2, 4, and 8~m on each side, and to synchronous cameras whose frustum overlap is at least 8\%. Each keypoint is triangulated from its pair with the largest angle. It becomes an anchor when at least one other view confirms it (reprojection below 2~px) and confirmations outnumber conflicts (above 4~px). RANSAC then fits planes to the anchors within the SLIC regions of the reference image, with a residual along the camera ray below $\max(0.1\,\mathrm m,2\%)$, at least six inliers, and an inlier ratio of at least 0.7. A plane is accepted when its plane-induced warp has a median ZNCC of at least 0.5 in the other views and anchors from any camera occlude at most 10\% of its support. Only depths of 5--45~m are kept. Each ray is intersected with the accepted planes. The hit must fall inside the inlier convex hull, and the nearest surface wins. MVS+R replaces $R$ wherever a plane is hit.

\subsection{Baseline Variants}

\noindent\textbf{L3DR tuning.}
We tried three changes to L3DR (Table~\ref{tab:supp_l3dr}). Selecting the checkpoint on the development split and scaling the learning rate to the smaller batch each move recall by less than 0.5 percentage points. Feeding L3DR the second sample, with rotation and flip augmentation, does raise its recall. STAR is still ahead on both subsets. For checkpoint selection we take, among epochs 10--50 (each with PreciseBN), the highest-recall checkpoint whose F1 and CD are no worse than those of $R$; all nine runs had one. The scaled learning rate is $2\times10^{-3}\times4/60$.

\begin{table}[h]
\centering
\caption{L3DR variants (three seeds each; scaled lr and + 2nd sample are L3DR variants). $\Delta$: STAR minus variant, recall in percentage points with 95\% CI.}
\label{tab:supp_l3dr}
\footnotesize
\setlength{\tabcolsep}{1.6pt}
\begin{tabular}{@{}lrlrl@{}}
\toprule
 & \multicolumn{2}{c}{PAI-Confirm} & \multicolumn{2}{c}{PAI-500} \\
\cmidrule(lr){2-3}\cmidrule(l){4-5}
Variant & Recall & $\Delta$ & Recall & $\Delta$ \\
\midrule
Unrectified & 35.58 & $+5.51\,[4.50,6.60]$ & 34.56 & $+4.70\,[4.32,5.08]$ \\
L3DR, last & 35.08 & $+6.01\,[4.89,7.27]$ & 34.38 & $+4.88\,[4.52,5.25]$ \\
L3DR, dev-sel. & 35.38 & $+5.71\,[4.60,6.97]$ & 34.70 & $+4.56\,[4.19,4.92]$ \\
Scaled lr, last & 34.29 & $+6.79\,[5.67,8.06]$ & 34.00 & $+5.27\,[4.91,5.62]$ \\
Scaled lr, dev-sel. & 35.46 & $+5.63\,[4.55,6.81]$ & 34.84 & $+4.42\,[4.05,4.79]$ \\
+ 2nd sample & 36.88 & $+4.21\,[3.26,5.23]$ & 36.61 & $+2.65\,[2.30,3.00]$ \\
\bottomrule
\end{tabular}
\end{table}

\noindent\textbf{MVS depth limit.}
Lifting the 5--45~m plane-depth limit adds planes out to about 100~m, yet coverage beyond 40~m stays small, and no plane beyond 60~m yields a correct range (Table~\ref{tab:supp_mvs}). MVS+R recall changes by $+0.03$ percentage points. STAR stays ahead by 3.22 points in recall and 0.106~m in CD.

\begin{table}[h]
\centering
\caption{MVS on PAI-Confirm with and without the 5--45~m limit, by reference range. Cov.: share of rays with a verified plane; Acc.: share of covered rays within 1~m; $R$ acc.: unrectified accuracy on the same rays (all in \%).}
\label{tab:supp_mvs}
\footnotesize
\setlength{\tabcolsep}{2.2pt}
\begin{tabular}{@{}lrrrrr@{}}
\toprule
Range (m) & 0--10 & 10--20 & 20--40 & 40--60 & $\ge$60 \\
\midrule
Cov., 5--45 m & 6.5 & 9.3 & 7.2 & 2.2 & 0.3 \\
Cov., no limit & 6.7 & 9.3 & 7.2 & 3.0 & 0.4 \\
Acc., 5--45 m & 94.0 & 87.4 & 74.1 & 46.1 & 0.0 \\
Acc., no limit & 93.5 & 87.2 & 74.0 & 51.8 & 0.0 \\
$R$ acc., no limit & 81.2 & 47.2 & 20.9 & 7.7 & 2.1 \\
\bottomrule
\end{tabular}
\end{table}

\noindent\textbf{Direct reconstruction.}
We also evaluate three camera-only reconstructions on their own (Table~\ref{tab:supp_recon}): the depths behind DA3+R and MVS+R, and a ray-wise ZNCC search that reconstructs ranges directly from temporal camera frames. Without candidates, the search returns a range for almost every ray, but only 14.6\% are within 1~m, while $R$ reaches 41.4\% on the same rays. DA3 covers 37.9\% of the rays. MVS covers 6.9\%, and 83.9\% of those are within 1~m. With fallback to $R$, the best reconstruction, MVS+R, still trails STAR by 3.24 points in recall. The search also adds about 221~s per frame.

The search samples 2.5--90~m along each ray at 256 coarse points uniform in inverse depth, then refines each of the two highest peaks within one coarse step at quarter-step resolution. Views are chosen as in the far-range search. From same-camera frames at $k\in\{\pm1,\pm3,\pm6,\pm10,\pm15\}$ it keeps the three with the largest pixel shift per meter and requires at least two valid views; ZNCC windows are $11\times11$. The + R variant replaces $R$ where the peak ZNCC is at least 0.7 and the peak prominence at least 0.2. These thresholds, like those of DA3+R, were selected on the development split.

\begin{table}[h]
\centering
\caption{Direct reconstruction on PAI-Confirm. Cov.: share of rays with a reconstructed range; Acc.: share of covered rays within 1~m, with the accuracy of $R$ on the same rays in parentheses. Reconstruction-only outputs count rays without a range as misses. F1 and CD are not reported for MVS alone. Cov., Acc., recall, and F1 in \%; CD in m.}
\label{tab:supp_recon}
\footnotesize
\setlength{\tabcolsep}{2.4pt}
\begin{tabular}{@{}lrrrrr@{}}
\toprule
Method & Cov. & Acc. ($R$) & Recall & F1 & CD \\
\midrule
Unrectified $R$ & -- & -- & 35.58 & 75.60 & 0.897 \\
\midrule
\multicolumn{6}{@{}l}{\textit{Reconstruction only}} \\
ZNCC search & \textbf{100.0} & 14.6 (41.4) & 12.25 & 54.39 & 1.543 \\
DA3 & 37.9 & 48.5 (52.3) & 15.79 & 53.02 & 3.286 \\
MVS & 6.9 & \textbf{83.9} (45.9) & 5.00 & -- & -- \\
\midrule
\multicolumn{6}{@{}l}{\textit{Reconstruction with fallback to $R$}} \\
ZNCC search + R & -- & -- & 34.56 & 77.11 & 0.848 \\
DA3+R & -- & -- & 35.41 & 75.35 & 0.900 \\
MVS+R & -- & -- & 37.84 & 77.47 & 0.846 \\
\midrule
\rowcolor{oursbg} STAR & -- & -- & \textbf{41.09} & \textbf{80.71} & \textbf{0.739} \\
\bottomrule
\end{tabular}
\end{table}

\section{Analysis and Ablations}
\label{app:cand}

\subsection{Candidate Pool and Oracle Analysis}

\noindent\textbf{Candidate oracle.}
Table~\ref{tab:supp_oracle} measures how often the candidate pool contains a correct range. We count rays on which both the reference and the generated scan return ($\mathcal G\cap\mathcal V_0$), pooled over all rays of PAI-Confirm. Some candidate in the full pool lies within 1~m on 61.99\% of them. $R$ is correct on 41.39\%, and STAR on 48.21\%. STAR realizes 33.1\% of the net oracle gain, defined as (STAR correct $-$ $R$ correct)/(oracle correct $-$ $R$ correct). It corrects 59.8\% of the recoverable errors, that is, rays where $R$ is wrong and the full pool contains a correct candidate. It also turns 13.4\% of the rays where $R$ is correct into errors. All three figures are ratios of ray counts.

Because the return mask is fixed, a ray can be corrected only where the generated scan also returns, which holds for 85.60\% of reference returns on PAI-Confirm. Averaged over frames and the three chains, the candidate pool reaches 53.40\% of reference returns, and STAR's recall is 41.09\%.

\begin{table}[h]
\centering
\caption{Candidate-pool oracle on PAI-Confirm (rays with both returns; seed-0 pool). Unique: full pool minus the pool without that source, with 95\% CI.}
\label{tab:supp_oracle}
\footnotesize
\setlength{\tabcolsep}{3pt}
\begin{tabular}{@{}lr@{\hspace{10pt}}lr@{}}
\toprule
Pool & Oracle & Source & Unique \\
\midrule
R & 41.39 & S & $+7.89\,[7.03,8.79]$ \\
RB & 45.76 & I & $+4.70\,[4.28,5.13]$ \\
RBS & 56.26 & B & $+2.13\,[1.83,2.49]$ \\
RBI & 53.00 & F & $+0.99\,[0.85,1.14]$ \\
RBSI & 61.00 & & \\
RBSIF & 61.99 & & \\
\bottomrule
\end{tabular}
\end{table}

\begin{figure*}[t]
\centering
\includegraphics[width=0.85\textwidth]{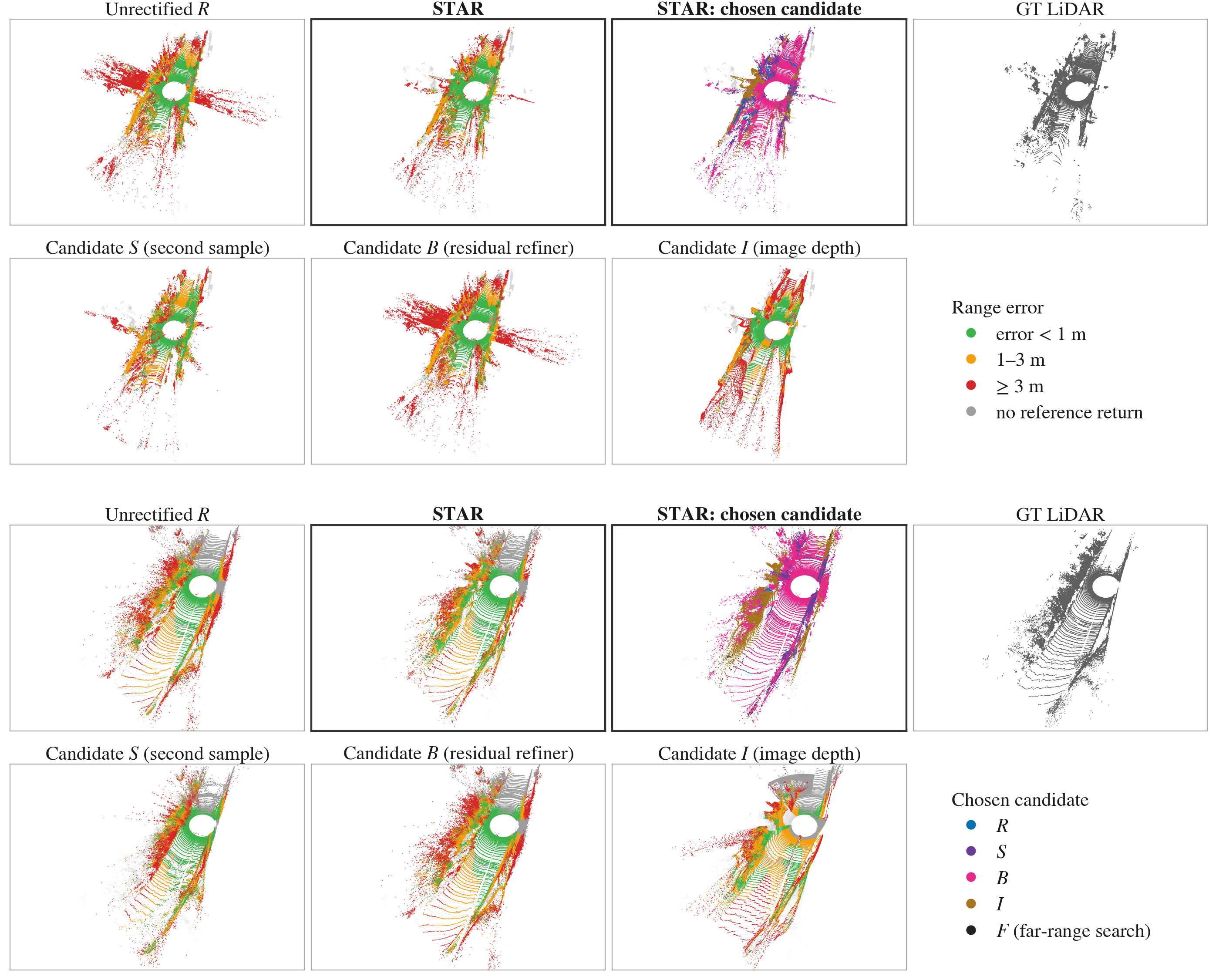}
\caption{\textbf{Candidates and STAR on PAI.} Two frames. For each frame, the first row shows the unrectified scan $R$, STAR, the candidate STAR takes on each ray, and the GT LiDAR; the second row shows candidates $S$, $B$, and $I$. A ray is assigned to the candidate within 0.11~m of the STAR range (plane refinement moves a range by at most 0.1~m) and otherwise to the far-range search $F$. Colors give the per-ray range error $e$: green ($e<1$~m), orange ($1\le e<3$~m), and red ($e\ge3$~m); light gray shows GT LiDAR.}
\label{fig:supp_cand}
\end{figure*}

\noindent\textbf{Candidate space versus selection.}
When a correct candidate exists, STAR selects it on 76.9\% of rays, against 66.8\% for $R$ and 67.2\% for the fixed evidence rule. Among rays that remain wrong, the share for which a correct candidate existed falls from 35.1\% for $R$ to 27.8\% for STAR. These numbers use the pool $\{R,B,I,S,F\}$ on rays with both returns, as ray-count ratios per chain averaged over the three chains. Figure~\ref{fig:supp_cand} shows two PAI frames. Different regions of the same scan take different candidates, and STAR removes most of the flying points present in $R$ and $B$.

\subsection{Component Ablations}

\begin{table}[h]
\centering
\caption{Component ablations on PAI-Confirm (variant minus full STAR), with 95\% CIs for $\Delta$Recall. Recall and Fly in percentage points; RMSE in m.}
\label{tab:supp_ablation}
\footnotesize
\setlength{\tabcolsep}{3pt}
\begin{tabular}{@{}lrrr@{}}
\toprule
Variant & $\Delta$Recall & $\Delta$RMSE & $\Delta$Fly \\
\midrule
\multicolumn{4}{@{}l}{\textit{Retrained variants: three seeds}} \\
w/o S & $-2.49\,[-3.19,-1.92]$ & $+0.25$ & $+0.04$ \\
w/o I & $-1.10\,[-1.40,-0.82]$ & $+0.12$ & $-0.03$ \\
w/o B & $-0.49\,[-0.82,-0.18]$ & $+0.37$ & $-1.82$ \\
w/o $V_2$ & $-4.10\,[-5.15,-3.19]$ & $+0.28$ & $-0.39$ \\
w/o $V_1$ & $+0.12\,[+0.03,+0.21]$ & $+0.06$ & $-0.22$ \\
3 cameras only & $-1.57\,[-1.95,-1.20]$ & $+0.22$ & $-0.21$ \\
\midrule
\multicolumn{4}{@{}l}{\textit{Fixed networks: inference-time switches}} \\
Permuted $V_2$ & $-4.13\,[-5.00,-3.34]$ & $+0.44$ & $-1.12$ \\
w/o risk & $-0.03\,[-0.10,+0.03]$ & $-0.28$ & $+2.29$ \\
w/o smoothing & $-0.06\,[-0.08,-0.04]$ & $+0.04$ & $-0.21$ \\
w/o far-range & $-0.19\,[-0.26,-0.13]$ & $+0.01$ & $+0.06$ \\
\bottomrule
\end{tabular}
\end{table}

Table~\ref{tab:supp_ablation} reports the component ablations, with 95\% CIs for the recall differences. Table~\ref{tab:supp_incr} starts from the residual candidate alone and adds the inference settings one at a time, all with fixed networks. The residual candidate alone lowers RMSE by 0.51~m and CD by 0.011~m. Selecting among the candidates by the argmax of the scores then adds 6.15 points of recall. Adding the margin $\delta$ and the far-range stage raises F1 by 0.59 points and lowers CD by 0.009~m. The risk penalty lowers the flying-point rate by 2.50 points, but also lowers F1 by 0.28 points and raises RMSE by 0.32~m. Score smoothing changes recall by $+0.06$ points, and plane refinement only reduces plane roughness.

\begin{table}[h]
\centering
\caption{Incremental configurations on PAI-Confirm with fixed networks (three chains). Fly: flying-point rate (\%); Rough.: local plane roughness (cm).}
\label{tab:supp_incr}
\footnotesize
\setlength{\tabcolsep}{2.4pt}
\begin{tabular}{@{}lrrrrrr@{}}
\toprule
Configuration & Recall & F1 & CD & RMSE & Fly & Rough. \\
\midrule
Original $R$ & 35.58 & 75.60 & 0.897 & 9.74 & 25.67 & 2.77 \\
Residual candidate $B$ & 34.82 & 75.86 & 0.886 & 9.23 & 29.98 & 2.86 \\
Argmax of scores & 40.97 & 80.48 & 0.743 & 8.64 & 27.50 & 2.99 \\
+ $\delta$ and far-range stage & 41.01 & 81.07 & 0.734 & 8.65 & 28.14 & 3.05 \\
+ risk penalty & 41.02 & 80.79 & 0.735 & 8.97 & 25.64 & 3.00 \\
+ score smoothing & 41.08 & 80.70 & 0.739 & 8.93 & 25.85 & 2.92 \\
+ plane refinement & 41.09 & 80.71 & 0.739 & 8.93 & 25.85 & 2.82 \\
\bottomrule
\end{tabular}
\end{table}

\subsection{Alternative Selection Designs}

\noindent\textbf{Fixed evidence rule.}
On PAI-Confirm, the selected fixed evidence rule changes recall by $+0.19$ points. Learned selection without the far-range stage is 5.12 points above it.

The rule weighs $B$, $I$, and $S$ against $R$. A candidate is valid if it is available, has at least the minimum number of observations, and has a pixel separation of at least the minimum parallax. $R$ itself must be valid too. Among valid candidates the rule takes the highest ZNCC, with ties going to $R$, and switches only if that ZNCC exceeds the ZNCC of $R$ by more than $\eta$. An optional $V_1$ gate keeps $R$ whenever $R$ and $S$ agree within $\max(1\,\mathrm m,0.03\,d^R)$. We select among 90 configurations on the development split: $\eta\in\{0,0.05,0.1,0.2,0.3\}$, minimum parallax $\{0,2,4\}$~px, minimum observations $\{1,2,4\}$, with or without the $V_1$ gate. The selected rule uses $\eta=0.3$, 4~px, four observations, and the gate.

\noindent\textbf{Independent scores versus candidate classification.}
We retrain the scorer as a five-way softmax over candidates. With argmax decisions, it has 1.84 points lower recall, 2.50 points lower F1, and 0.075~m higher CD than the sigmoid scorer on PAI-Confirm. On rays with exactly one correct candidate, its hit rate is 34.4\%, against 46.9\% for the sigmoid scorer. When softmax adopts a candidate other than $B$ only if its probability exceeds $p_B$ by more than $\delta$, softmax minus sigmoid is $+0.26$ points of recall, $-0.09$ points of F1, and $+0.004$~m of CD.

The softmax has five outputs: $B$, $R$, $I$, $S$, and ``none correct''. Candidates, inputs, backbone, data, seeds, training budget, and development-split selection are unchanged, and unavailable candidates are masked out. The target set $T$ holds the available candidates within 1~m of the reference. It is $\{\text{none}\}$ when no such candidate exists, including rays without a reference return. The loss is $-\log\sum_{k\in T}p_k$, averaged over $\mathcal V_0$. At inference, a ray whose argmax is $B$ or ``none correct'' keeps $B$, so the return mask is unchanged. Both variants stop at core selection, where the sigmoid scorer uses STAR's rule, the argmax of $q_{i,k}+\delta\,\mathbf 1[k{=}B]$.

\begin{figure}[t]
\centering
\includegraphics[width=0.92\columnwidth]{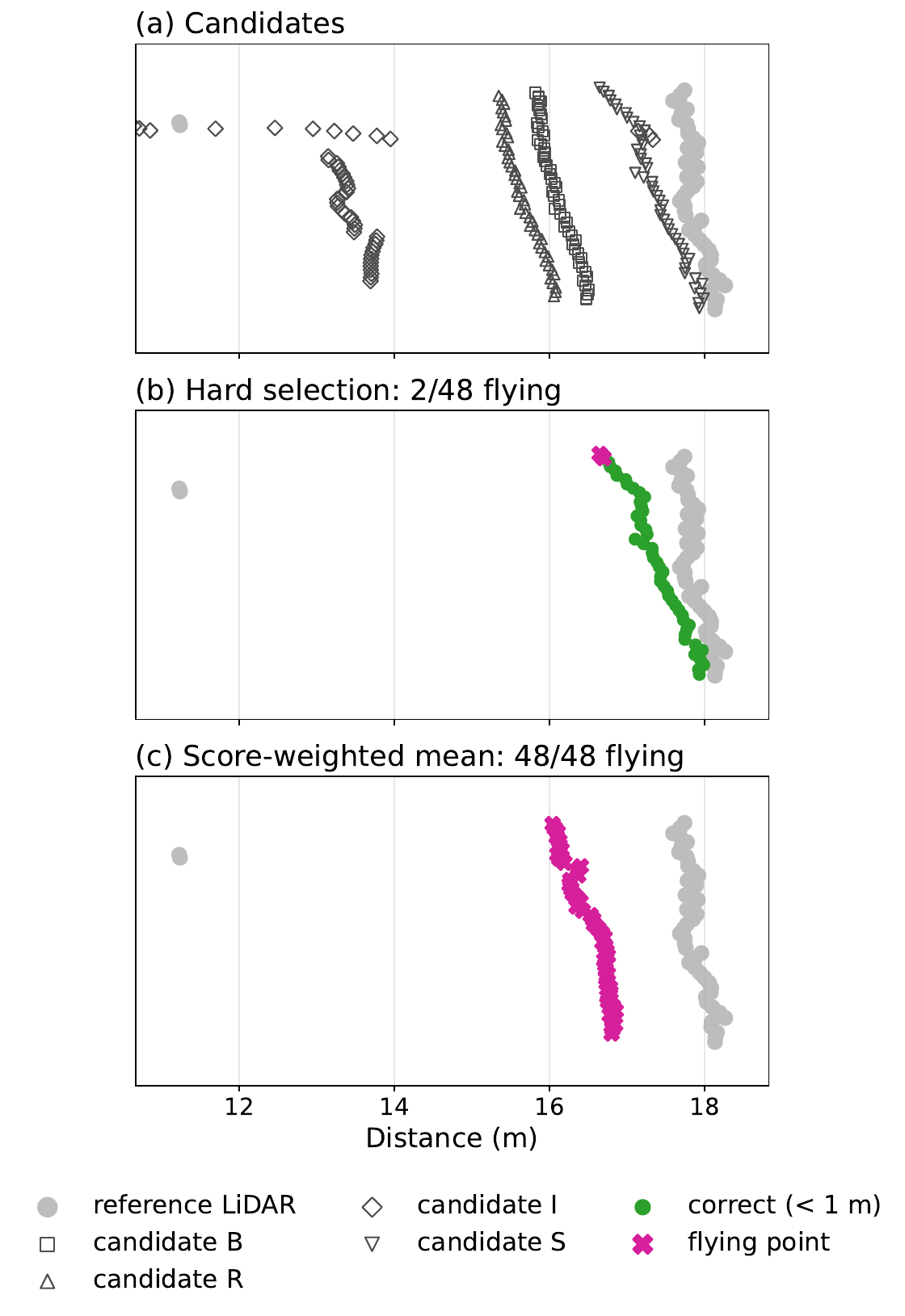}
\caption{Hard selection versus weighted fusion on one scan line (48 adjacent rays, top-down view, PAI-Confirm; distance from the sensor on the horizontal axis). Gray: GT LiDAR. (a) Candidate ranges. (b) Hard selection takes one candidate per ray. (c) The score-weighted mean of the same candidates places the points between surfaces.}
\label{fig:supp_fusion}
\end{figure}

\noindent\textbf{Hard selection versus weighted fusion.}
Hard selection always returns a range that one candidate supports. Weighted fusion does not. Temperature fusion places 12.0\% of rays more than 1~m from every candidate, and the score-weighted mean places 22.1\% (Table~\ref{tab:supp_fusion}). Both raise the flying-point rate, while lowering RMSE and the share of errors above 10~m. Temperature fusion gains 0.58 points of recall and lowers RMSE by 0.47~m, at the cost of 2.19 points more flying points. The score-weighted mean changes recall by $-0.42$ points, which is not a significant change, and adds 5.13 points of flying points. Figure~\ref{fig:supp_fusion} illustrates the mechanism. Candidates often lie on different surfaces. Hard selection lands on one of them, and averaging lands between them.

We keep the candidates and the frozen scores of each chain and change only the output rule, again up to core selection. The score-weighted mean returns $\sum_k q_{i,k}d_{i,k}/\sum_k q_{i,k}$ over available candidates. Temperature fusion weights candidates by $\exp\!\big((q_{i,k}+\delta\,\mathbf 1[k{=}B])/T\big)$ and recovers hard selection as $T\rightarrow0$. $T\in\{0.01,0.02,0.05,0.1,0.2,0.5\}$ is selected per chain on the development split with the rule of Sec.~\ref{app:protocol}, giving $T=0.05$, $0.02$, and $0.02$.

\begin{table}[h]
\centering
\caption{Hard selection versus weighted fusion on PAI-Confirm (core selection: candidates $B$, $R$, $I$, $S$ with frozen scores, no risk penalty, smoothing, far-range stage, or plane refinement; hard selection takes the argmax of $q_{i,k}+\delta\,\mathbf 1[k{=}B]$; three chains). Fly: flying-point rate; $\ge$10\,m: share of rays with error above 10~m; Interm.: share of rays more than 1~m from every available candidate. Rates in \%.}
\label{tab:supp_fusion}
\footnotesize
\setlength{\tabcolsep}{1.9pt}
\begin{tabular}{@{}lrrrrrrr@{}}
\toprule
Output rule & Recall & F1 & CD & RMSE & Fly & $\ge$10\,m & Interm. \\
\midrule
Hard selection & 40.78 & 80.34 & 0.760 & 8.66 & 28.20 & 11.39 & 0.0 \\
Temp.\ fusion & 41.36 & 80.64 & 0.766 & 8.19 & 30.39 & 10.90 & 12.0 \\
Weighted mean & 40.36 & 79.69 & 0.800 & 7.91 & 33.33 & 10.51 & 22.1 \\
\bottomrule
\end{tabular}
\end{table}

\subsection{Error Analysis by Range}

\noindent\textbf{Source of the RMSE gap.}
Range regression and multi-sample aggregation achieve lower RMSE than STAR. Over full outputs on PAI-Confirm (three chains and three regression seeds), STAR has 1.02 points more rays with errors above 10~m than range regression, and a 1.18~m higher RMSE. On each method's own rays with errors below 10~m, STAR's RMSE is lower by 0.172~m. On the common rays where both errors are below 10~m, which make up 85.8\% of rays with both returns, it is lower by 0.056~m. Its flying-point rate is lower by 10.38 points. Against Kmed4, the corresponding differences are $+0.81$ points of errors above 10~m, $-0.098$~m and $-0.013$~m of RMSE on the own and common rays, and $-4.48$ points of flying points.

\noindent\textbf{Range-binned results.}
Table~\ref{tab:supp_rbin} splits PAI-Confirm by reference range. STAR has the highest recall in every bin. Its F1 gain over $R$ grows with range: $+2.81$, $+6.11$, and $+10.18$ points in the three bins. At 40--90~m, recall rises from 4.82\% for $R$ to 6.80\%. STAR's RMSE is the lowest at 6.5--20~m and the highest at 40--90~m, so the RMSE gap to regression arises at long range. There, STAR's recall still exceeds that of regression by 0.96 points, and its F1 by 3.08 points.

\begin{table}[h]
\centering
\caption{PAI-Confirm by reference range. Recall in \%, RMSE in m.}
\label{tab:supp_rbin}
\footnotesize
\setlength{\tabcolsep}{3pt}
\begin{tabular}{@{}lrrrrrr@{}}
\toprule
& \multicolumn{2}{c}{6.5--20~m} & \multicolumn{2}{c}{20--40~m} & \multicolumn{2}{c}{40--90~m} \\
\cmidrule(lr){2-3}\cmidrule(lr){4-5}\cmidrule(l){6-7}
Method & Rec. & RMSE & Rec. & RMSE & Rec. & RMSE \\
\midrule
$R$ & 52.83 & 5.69 & 17.85 & 9.30 & 4.82 & 20.61 \\
Kmed4 & 58.54 & 4.00 & 22.97 & 7.07 & 5.81 & 18.77 \\
Range regression & 53.59 & 3.89 & 22.01 & \textbf{7.02} & 5.84 & \textbf{18.12} \\
\rowcolor{oursbg} STAR & \textbf{59.05} & \textbf{3.80} & \textbf{23.20} & 7.97 & \textbf{6.80} & 21.73 \\
\bottomrule
\end{tabular}
\end{table}

\noindent\textbf{Image-depth scale.}
The image-depth scale is fitted to generated points. On Interim-B, the median ratio between the candidate and reference ranges is 0.97, 0.87, and 0.68 for 6.5--20, 20--40, and 40--90~m. As an oracle diagnostic, fitting the same scale to reference points raises the candidate's 1~m accuracy from 35.1\% to 47.3\%.

\section{Robustness and Generalization}
\label{app:robust}

\subsection{Calibration and Camera Layouts}

\noindent\textbf{Calibration and synchronization perturbations.}
Table~\ref{tab:supp_pert} reports evidence perturbations on Interim-A and Interim-B (110 samples, seed-0 chain). Rotations of $\pm0.3^\circ$ or offsets of $\pm50$~ms reduce the recall gain by less than 0.4 percentage points. Dropping half of the auxiliary observations reduces it by 0.86 points. Taken separately, the worse direction lowers recall by 0.40 points for $+0.3^\circ$ and by 0.32 points for $+50$~ms.

We perturb only the geometry used to compute image evidence. The reference scans, the generated scans $R$, $S$, and $B$, and all networks stay fixed, and we recompute the image-depth candidate, the $V_2$ evidence, and both far-range searches. A rotation turns each camera's extrinsic by the given angle about a random axis fixed per clip and camera, and the opposite sign uses the negated axis. A synchronization offset treats the LiDAR scan as captured the given time after the reference front-camera frame, and maps LiDAR points with the interpolated ego pose before every camera projection. View dropping removes each auxiliary (camera, frame offset) view with probability 0.5, with the same decision in $V_2$ and both searches.

\begin{table}[h]
\centering
\caption{Evidence perturbations (Interim-A + Interim-B). Gain: recall minus unrectified $R$; $\Delta$: change relative to the unperturbed chain (percentage points, 95\% CI). Signed perturbations are averaged over both directions.}
\label{tab:supp_pert}
\footnotesize
\setlength{\tabcolsep}{2.5pt}
\begin{tabular}{@{}lrlr@{}}
\toprule
Perturbation & Gain & $\Delta$Recall & $\Delta$F1 \\
\midrule
None & $+6.68$ & -- & -- \\
Rotation $\pm0.1^\circ$ & $+6.60$ & $-0.08\,[-0.15,-0.02]$ & $-0.05$ \\
Rotation $\pm0.3^\circ$ & $+6.29$ & $-0.39\,[-0.53,-0.26]$ & $-0.16$ \\
Sync $\pm20$~ms & $+6.60$ & $-0.08\,[-0.15,-0.02]$ & $-0.08$ \\
Sync $\pm50$~ms & $+6.42$ & $-0.27\,[-0.36,-0.18]$ & $-0.22$ \\
Drop 50\% aux.\ views & $+5.83$ & $-0.86\,[-1.17,-0.57]$ & $-0.68$ \\
\bottomrule
\end{tabular}
\end{table}

\noindent\textbf{Unseen camera layouts.}
We run the frozen seed-0 rectifier on camera layouts absent from training without retraining or reselection, rebuilding only the image-dependent caches (Table~\ref{tab:supp_layout}). Adding the front-tele camera, never seen in training, raises recall from 41.17\% to 41.23\%; inside its field of view (5.05\% of reference returns), recall rises from 38.71\% to 40.02\%, and other rays are unchanged. Two layouts contain none of the generator's conditioning cameras, and in the virtual pinhole rig each camera is replaced by a pinhole camera with the same center, $0.6\times$ its horizontal FoV, and a yaw of $\pm0.15\times$ its FoV, with images resampled from the fisheye frames. Every layout improves all four metrics over $R$, and the gain grows with image-candidate coverage.

\begin{table}[h]
\centering
\caption{Frozen seed-0 rectifier on unseen camera layouts (PAI-Confirm). Cov.: reference returns with an image-depth candidate (\%). Cameras: FW front-wide, CL/CR cross-left/right, RT rear-tele, FT front-tele (unseen). Recall and F1 in \%; CD and RMSE in m.}
\label{tab:supp_layout}
\footnotesize
\setlength{\tabcolsep}{3pt}
\begin{tabular}{@{}lrrrrr@{}}
\toprule
Layout & Cov. & CD$\downarrow$ & F1$\uparrow$ & Recall$\uparrow$ & RMSE$\downarrow$ \\
\midrule
$R$ & -- & 0.897 & 75.60 & 35.58 & 9.74 \\
Training rig (6) & 89.8 & 0.747 & 80.47 & 41.17 & 9.06 \\
+ FT (7) & \textbf{90.2} & \textbf{0.746} & \textbf{80.50} & \textbf{41.23} & \textbf{9.05} \\
CL, CR, RT, FT & 61.6 & 0.779 & 79.30 & 39.11 & 9.15 \\
CL, CR, RT & 58.5 & 0.781 & 79.22 & 38.97 & 9.17 \\
FW, FT & 29.5 & 0.811 & 77.93 & 37.22 & 9.33 \\
Virtual pinhole (6) & 71.7 & 0.786 & 78.89 & 38.89 & 9.40 \\
\bottomrule
\end{tabular}
\end{table}

\subsection{Challenging Conditions}

\noindent\textbf{Natural failure groups.}
Table~\ref{tab:supp_groups} groups PAI-Confirm rays (both returns; seed-0 chain) by condition. Gains persist under low parallax, low texture, and few observations; grouping samples by ego speed with all three chains gives $+5.86$, $+6.63$, and $+5.34$ points for 0.5--5, 5--10, and above 10~m/s, and $-0.36$ points for the five samples below 0.5~m/s.

\begin{table}[h]
\centering
\caption{Gains over $R$ in accuracy on rays with both returns (error below 1~m) by condition on PAI-Confirm (percentage points, 95\% CI). Low parallax: no valid observation or hypothesis separation below 2~px; low texture: reference-patch std.\ below the development 25th percentile.}
\label{tab:supp_groups}
\footnotesize
\setlength{\tabcolsep}{3pt}
\begin{tabular}{@{}llrl@{}}
\toprule
Factor & Group & Rays & Gain \\
\midrule
All & -- & 100\% & $+6.71\,[+5.51,+7.91]$ \\
Parallax & low & 16.9\% & $+4.26\,[+3.06,+5.48]$ \\
 & sufficient & 83.1\% & $+7.21\,[+5.91,+8.52]$ \\
Texture & low & 19.2\% & $+6.35\,[+4.12,+8.73]$ \\
 & normal & 80.8\% & $+6.79\,[+5.74,+7.84]$ \\
Observations & $\le2$ & 2.7\% & $+5.02\,[+1.72,+8.99]$ \\
 & $\ge3$ & 97.3\% & $+6.75\,[+5.56,+7.97]$ \\
Ego speed & $<0.5$~m/s & 4.6\% & $-0.53\,[-2.54,+2.13]$ \\
 & 0.5--5~m/s & 18.0\% & $+6.69\,[+4.43,+9.04]$ \\
 & $\ge5$~m/s & 77.4\% & $+7.14\,[+5.83,+8.49]$ \\
\bottomrule
\end{tabular}
\end{table}

\noindent\textbf{Moving objects.}
We group rays by PAI auto-labeled boxes and treat objects faster than 0.5~m/s as moving (about 2\% of rays with both returns). On moving objects, STAR reduces CD by 0.392~m and RMSE by 0.61~m and raises F1 by 2.91 points relative to the unrectified scan (Table~\ref{tab:supp_dyn}); recall rises by 0.61 points on moving objects and by 5.52 points on static objects.

\begin{table}[h]
\centering
\caption{Unrectified scan and STAR by region on the Interim-A, Interim-B, and PAI-Confirm sets (190 frames). Moving: boxes at $\geq$0.5~m/s. CD and F1 use points inside the boxes; recall and RMSE use rays whose reference points fall inside the boxes. Broken: share of rays correct in $R$ that STAR makes incorrect. F1, recall, and Broken in \%; CD and RMSE in m.}
\label{tab:supp_dyn}
\footnotesize
\setlength{\tabcolsep}{3pt}
\begin{tabular}{@{}llrrrrr@{}}
\toprule
Region & Method & CD$\downarrow$ & F1$\uparrow$ & Recall$\uparrow$ & RMSE$\downarrow$ & Broken$\downarrow$ \\
\midrule
Moving objects & $R$ & 1.841 & 82.37 & 37.49 & 9.92 & -- \\
 & STAR & \textbf{1.449} & \textbf{85.27} & \textbf{38.10} & \textbf{9.31} & 28.40 \\
\midrule
Static objects & $R$ & 1.629 & 81.94 & 37.94 & 10.86 & -- \\
 & STAR & \textbf{1.061} & \textbf{86.68} & \textbf{43.46} & \textbf{10.00} & 21.44 \\
\midrule
Background & $R$ & 0.906 & 74.85 & 40.85 & 9.66 & -- \\
 & STAR & \textbf{0.745} & \textbf{80.11} & \textbf{47.69} & \textbf{8.99} & 12.77 \\
\bottomrule
\end{tabular}
\end{table}

\subsection{Domain Transfer}

Table~\ref{tab:supp_transfer} reports the frozen-rectifier transfer with 95\% CIs. Recall improves in 19 of 20 German and all Spanish clips, and night and day gains do not differ significantly (night minus day: $-0.45$  points). A retrained chain without $V_2$ improves recall by $+1.86$ and $+0.19$ points in Germany and Spain, so the transferred gains depend on image evidence.

\begin{table}[h]
\centering
\caption{Frozen-rectifier transfer (20 clips each). Differences are rectified minus unrectified, with 95\% CI; recall and F1 in percentage points, RMSE in m.}
\label{tab:supp_transfer}
\footnotesize
\setlength{\tabcolsep}{1.4pt}
\begin{tabular}{@{}lrrr@{}}
\toprule
Domain & $\Delta$Recall & $\Delta$F1 & $\Delta$RMSE \\
\midrule
Germany & $+5.37\,[3.61,7.29]$ & $+4.94\,[3.44,6.64]$ & $-0.55\,[-0.89,-0.20]$ \\
Spain & $+4.82\,[3.77,5.97]$ & $+4.28\,[2.91,5.73]$ & $-0.55\,[-0.76,-0.34]$ \\
Night & $+5.54\,[4.20,7.06]$ & $+5.15\,[4.26,6.16]$ & $-0.38\,[-0.62,-0.11]$ \\
Day & $+5.99\,[4.42,7.80]$ & $+5.01\,[3.63,6.49]$ & $-0.53\,[-0.73,-0.34]$ \\
\bottomrule
\end{tabular}
\end{table}

\subsection{Other Generators}

\begin{figure*}[t]
\centering
\includegraphics[width=0.62\textwidth]{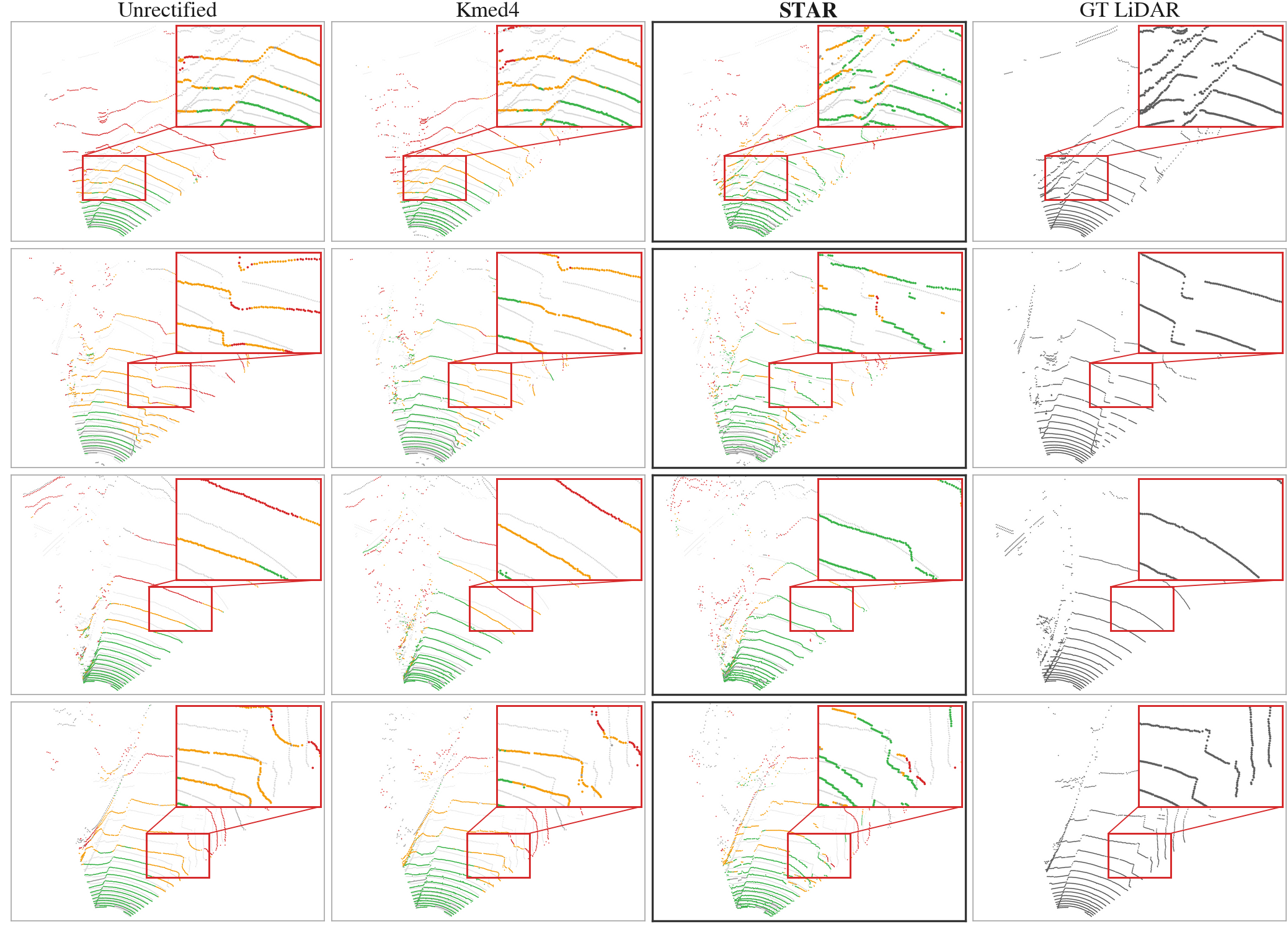}
\caption{\textbf{T2LDM++ on nuScenes.} Four held-out scenes. Red boxes mark the enlarged regions. Colors give the per-ray range error $e$: green ($e<1$~m), orange ($1\le e<3$~m), and red ($e\ge3$~m); light gray shows GT LiDAR, and dark gray marks predictions without a reference return.}
\label{fig:supp_t2ldm}
\end{figure*}

\noindent\textbf{T2LDM++.}
With the retrained pipeline (Fig.~\ref{fig:supp_t2ldm}), STAR lowers CD from 0.436 to 0.409~m, raises F1 from 89.43\% to 90.87\%, and lowers RMSE from 2.31 to 2.17~m on the 76 held-out scenes, and recall changes by $+0.28$  points; a four-sample median, which uses four generator samples instead of two, reaches 66.69\% recall and 0.383~m CD on this generator.

\noindent\textbf{nuScenes without generator fine-tuning.}
We retrain STAR on scans from the released Cosmos LiDAR generator without nuScenes fine-tuning, with the same scene sets, code, and selection (three chains), and evaluate once on the 119 held-out scenes (Table~\ref{tab:supp_nus_nofinetune}). Recall improves by $+13.02$  points, in all 119 scenes, and a candidate within 1~m of the reference exists for 47.3\% of rays with both returns, compared with 65.0\% after fine-tuning.

\begin{table}[h]
\centering
\caption{nuScenes held-out scenes (119) with and without generator fine-tuning. Recall and F1 in \%; CD and RMSE in m.}
\label{tab:supp_nus_nofinetune}
\footnotesize
\setlength{\tabcolsep}{3pt}
\begin{tabular}{@{}llrrrr@{}}
\toprule
Generator & Method & CD$\downarrow$ & F1$\uparrow$ & Recall$\uparrow$ & RMSE$\downarrow$ \\
\midrule
Released & $R$ & 2.112 & 50.13 & 13.93 & 14.63 \\
 & STAR & \textbf{1.832} & \textbf{55.91} & \textbf{26.95} & \textbf{13.96} \\
\midrule
Fine-tuned & $R$ & 1.455 & 62.44 & 36.29 & 9.44 \\
 & STAR & \textbf{1.304} & \textbf{67.47} & \textbf{39.26} & \textbf{8.42} \\
\bottomrule
\end{tabular}
\end{table}

\begin{figure*}[t]
\centering
\includegraphics[width=0.62\textwidth]{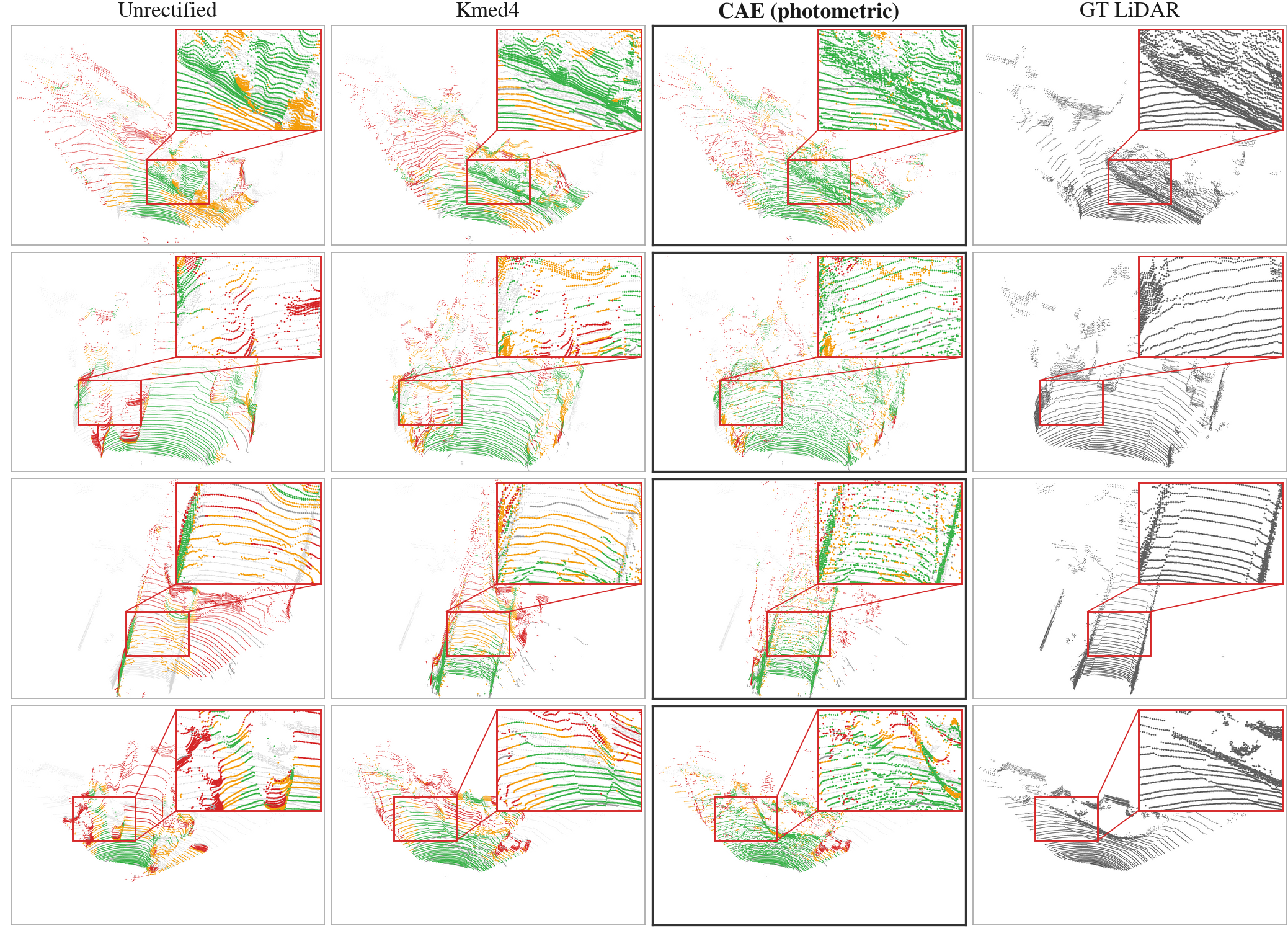}
\caption{\textbf{LiDM on KITTI-360.} Four frames from four sequences; the CAE (photometric) column shows the photometric branch of the Camera-Adaptive Evidence (CAE) verifier within the camera FoV. Red boxes and colors follow Fig.~\ref{fig:supp_t2ldm}.}
\label{fig:supp_kitti}
\end{figure*}

\noindent\textbf{KITTI-360/LiDM.}
The camera-FoV rule gains over the aligned four-sample median are positive in all six sequences, averaging $+4.94$ points.LiDM outputs $64\times1024$ range images that do not fit the input of STAR's trained networks, so this experiment uses only the photometric branch of the Camera-Adaptive Evidence (CAE) verifier, without training (Fig.~\ref{fig:supp_kitti}). We draw four samples (50-step DDIM, $\eta=1$). Since the output azimuth is not anchored to the camera, each sample is aligned by a circular column shift chosen without ground truth: we search shifts from $-512$ to $496$ in steps of 16 and then within $\pm8$ in steps of 2, maximizing the mean ZNCC over camera-FoV cells and excluding shifts with fewer than half the median number of valid cells. The candidates are the four aligned samples and their per-ray median. Evidence is the mean $11\times11$ ZNCC on the left grayscale camera at frame offsets $+1$ to $+3$. A ray takes the highest-ZNCC candidate among those with at least $m=3$ valid views when two or more such candidates exist, and otherwise keeps the median; $m$ was selected on sequence 0007, which is not an evaluation sequence.

\begin{figure*}[t]
\centering
\includegraphics[width=0.58\textwidth]{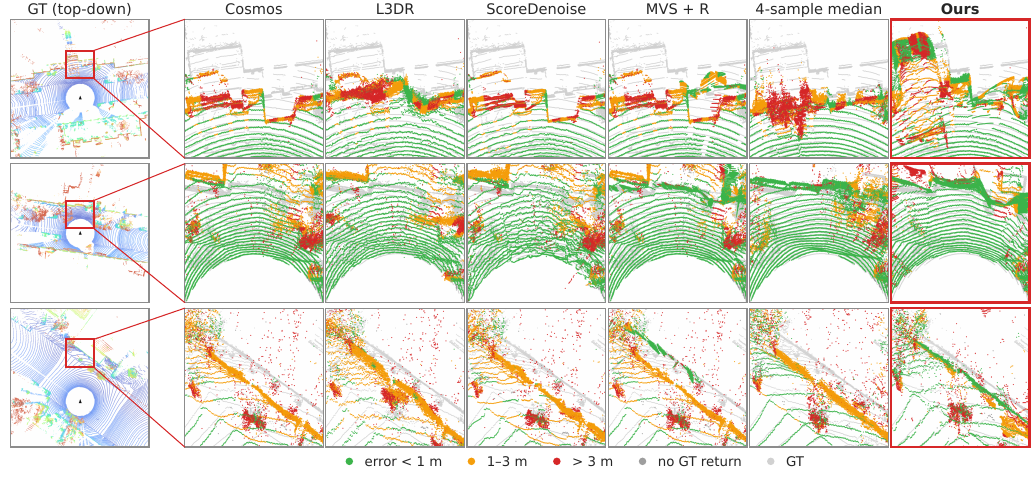}
\caption{Top-down comparison on representative PAI frames. Left: GT LiDAR colored by height (the triangle marks the ego vehicle, heading up). Right: magnified regions colored by per-ray range error: green ($<1$~m), orange (1--3~m), red ($\ge3$~m); dark gray marks rays without a reference return and light gray shows GT LiDAR.}
\label{fig:supp_bev}
\end{figure*}

\begin{figure*}[t]
\centering
\includegraphics[width=0.58\textwidth]{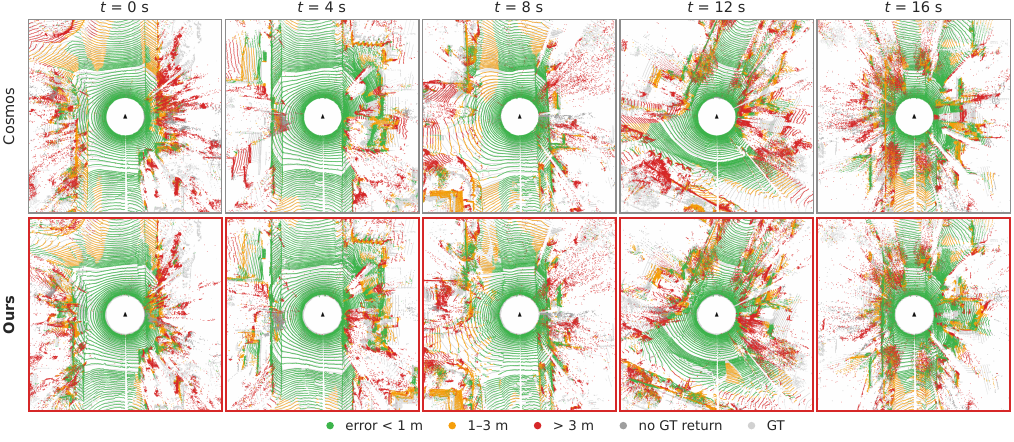}
\caption{Top-down error maps for one test clip at five timestamps 4~s apart (top: Cosmos; bottom: STAR; $\pm32$~m around the ego vehicle). Colors as in Fig.~\ref{fig:supp_bev}.}
\label{fig:supp_seq}
\end{figure*}

\begin{figure*}[t]
\centering
\includegraphics[width=0.58\textwidth]{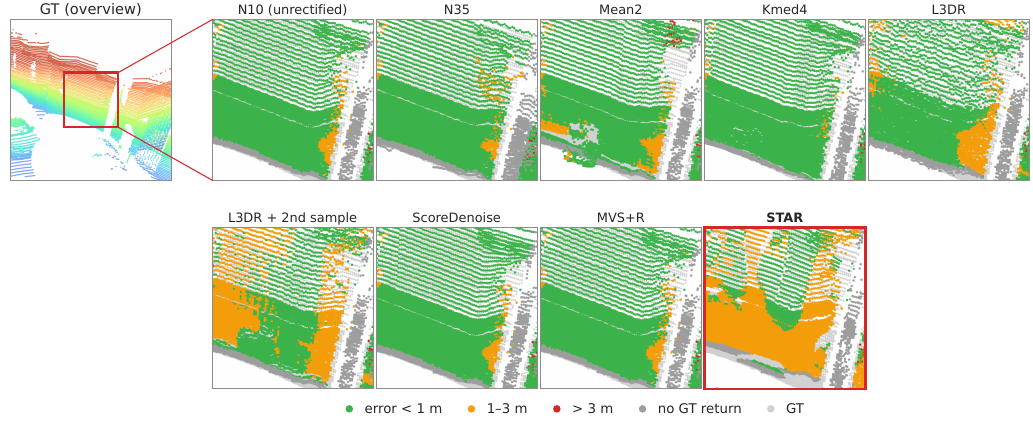}
\caption{Failure case. All methods on the same magnified window. Colors as in Fig.~\ref{fig:supp_bev}.}
\label{fig:supp_fail}
\end{figure*}

\section{Computational Cost}
\label{app:cost}

Table~\ref{tab:supp_cost} reports steady-state per-frame time on an exclusively used GPU. Rectification takes 77.3~s per frame (three runs: 76.5--78.4~s) with 0.8~GiB peak memory, versus 154.9~s and 43.3~GiB for one generation; far-range search (42.3~s) and temporal evidence (22.6~s) dominate, and the remaining stages take 12.4~s. Post-generation times of external baselines are 0.13~s (L3DR), 70.0~s (ScoreDenoise), 80.4~s (MVS), and about 9.7~s (DA3, measured on shared GPUs). Training the three chains (18 networks: three residual refiners, three scorers, six cross-fitting scorers, three far-range heads, and three risk networks, 3000 steps each on one GPU) takes 12.4 GPU-hours; the evidence caches and chain selection that depend on the residual refiner take 37.9 GPU-hours, for 50.3 GPU-hours in total. Generating the training and development scans (two samples for each of the 256 training frames and 20 development samples, 532 generations at 154.9~s each) takes 22.9 GPU-hours.

\begin{table}[h]
\centering
\caption{Per-frame cost and PAI-500 recall.}
\label{tab:supp_cost}
\footnotesize
\setlength{\tabcolsep}{3pt}
\begin{tabular}{@{}lrrrr@{}}
\toprule
Configuration & Gen. & Time (s) & Rel. & Recall \\
\midrule
N10 & 1 & 154.9& 1.00$\times$& 34.56 \\
N35 (35 steps) & 1 & 499.0 & 3.22$\times$ & 36.35 \\
Kmed4 & 4 & 619.9 & 4.00$\times$ & 38.82 \\
\rowcolor{oursbg} STAR & 2 & 387.2 & 2.50$\times$ & 39.26\\
\bottomrule
\end{tabular}
\end{table}

\section{Additional Results}
\label{app:more}

\noindent\textbf{PAI-500 and multi-sample aggregation.}
STAR improves recall in 447 of 500 PAI-500 clips. Against Kmed4, which uses four generator samples instead of two, STAR changes recall by $+0.44$, F1 by $+0.59$, and CD by $-0.044$ m on PAI-500, and CD by $-0.040$ m and recall by $+0.61$ points on PAI-Confirm; its RMSE on PAI-500 is 1.06 m higher.

\noindent\textbf{Additional visualizations.}
Figure~\ref{fig:supp_bev} compares methods from above on representative PAI frames, Fig.~\ref{fig:supp_seq} shows one test clip over 16~s, and Figs.~\ref{fig:supp_t2ldm} and~\ref{fig:supp_kitti} show full scenes from the two other generators.

\section{Limitations and Future Work}
\label{app:vis}

\noindent\textbf{Failure cases.}
Figure~\ref{fig:supp_fail} shows a failure case: STAR moves a correctly generated wall to a wrong range, whereas most baselines keep it.

\noindent\textbf{Limitations.}
STAR relies on two inputs: the returns of the generated scan and the temporal image evidence.
Because it keeps the return mask, it corrects rays on which the generator returns, which cover 85.60\% of the reference returns on PAI-Confirm.
The temporal evidence assumes ego motion and a static scene, and both assumptions hold for most of the data.
Stationary frames account for only 4.6\% of the rays, and on low-parallax rays STAR still raises the accuracy on rays with both returns by 4.26 points (Table~\ref{tab:supp_groups}).
Moving objects cover about 2\% of the rays, and on them STAR lowers CD by 0.392~m, raises F1 by 2.91 points, and raises recall by 0.61 points (Table~\ref{tab:supp_dyn}).
The verification adds 77~s and 0.8~GiB per frame, half the time of one generation (Sec.~\ref{app:cost}).

\noindent\textbf{Future work.}
Predicting returns on rays that the generator leaves empty would extend the correction beyond the generated return mask, and motion-aware evidence that follows moving objects across frames would replace the static-scene assumption. Since far-range search and temporal evidence take most of the run time, sharing them across adjacent frames could also lower the cost.

\end{document}